\documentclass[lettersize,journal]{IEEEtran}
\usepackage{amsmath,amsfonts}
\usepackage{algorithmic}
\usepackage{algorithm}
\usepackage{array}
\usepackage[caption=false,font=normalsize,labelfont=sf,textfont=sf]{subfig}
\usepackage{textcomp}
\usepackage{stfloats}
\usepackage{url}
\usepackage{verbatim}
\usepackage{graphicx}
\usepackage{cite}
\usepackage{ulem}
\usepackage{url}

\usepackage{scalerel}
\usepackage{color}
\usepackage{tikz}
\usetikzlibrary{svg.path}
\definecolor{orcidlogocol}{HTML}{A6CE39}
\tikzset{
  orcidlogo/.pic={
    \fill[orcidlogocol] svg{M256,128c0,70.7-57.3,128-128,128C57.3,256,0,198.7,0,128C0,57.3,57.3,0,128,0C198.7,0,256,57.3,256,128z};
    \fill[white] svg{M86.3,186.2H70.9V79.1h15.4v48.4V186.2z}
                 svg{M108.9,79.1h41.6c39.6,0,57,28.3,57,53.6c0,27.5-21.5,53.6-56.8,53.6h-41.8V79.1z M124.3,172.4h24.5c34.9,0,42.9-26.5,42.9-39.7c0-21.5-13.7-39.7-43.7-39.7h-23.7V172.4z}
                 svg{M88.7,56.8c0,5.5-4.5,10.1-10.1,10.1c-5.6,0-10.1-4.6-10.1-10.1c0-5.6,4.5-10.1,10.1-10.1C84.2,46.7,88.7,51.3,88.7,56.8z};
  }
}
\newcommand\orcidicon[1]{\href{https://orcid.org/#1}{\mbox{\scalerel*{
\begin{tikzpicture}[yscale=-1,transform shape]
\pic{orcidlogo};
\end{tikzpicture}
}{|}}}}
\usepackage{hyperref}
\hypersetup{
    colorlinks=true,
    linkcolor=blue,
    filecolor=black,      
    urlcolor=magenta,
    citecolor=purple
}
\usepackage{xcolor}
\usepackage{ulem}
\usepackage{multirow}
\usepackage{colortbl}
\usepackage{makecell,booktabs}
\usepackage{etoc} 
\usepackage{amssymb}
\usepackage[pagewise]{lineno}
\usepackage[table]{xcolor}

\newcommand{\settablefont}{\fontsize{7.3}{12.5}\selectfont}

\usepackage{xspace}
\usepackage{pifont}

\usepackage{etoolbox}
\usepackage{adjustbox}
\usepackage{capt-of}
\usepackage{needspace}
\usepackage{placeins}
\usepackage{longtable}
\usepackage{tabularx}

\DeclareRobustCommand{\ourmethod}{{\fontfamily{lmtt}\fontseries{b}\selectfont TailorSeg}\xspace}
\newcommand{\clgray}[1]{{\color{gray}#1}}
\definecolor{resultpurple}{HTML}{F5EDFC}
\definecolor{darkgrey}{RGB}{120,120,120}
\definecolor{mygrey}{RGB}{200,200,200}

\definecolor{violet}{RGB}{128,0,128}
\definecolor{teal}{RGB}{0,128,128}
\definecolor{citeblue}{RGB}{0,102,204}

\title{TailorSeg: Frequency, Scale, and Geometry Calibration \\for Open-Vocabulary Segmentation}

\author{
Sicen Guo$^{\orcidicon{0009-0000-8079-8056}\,}$,
Kuan-Hsun Chen$^{\orcidicon{0009-0000-0888-7580}\,}$,
Ruiheng Wang$^{\orcidicon{0009-0003-3711-4458}\,}$,
Jiahang Li$^{\orcidicon{0009-0005-8379-249X}\,}$,
Yukki Hong$^{\orcidicon{0009-0001-0800-4343}\,}$,
Xiaoyu Tang$^{\orcidicon{0000-0002-6038-9623}\,}$,\\
Wei Ye$^{\orcidicon{0000-0002-3784-7788}\,}$,
Hanli Wang$^{\orcidicon{0000-0002-9999-4871}\,}$,~\IEEEmembership{Senior Member,~IEEE},
Rui Fan$^{\orcidicon{0000-0003-2593-6596}\,}$,~\IEEEmembership{Senior Member,~IEEE}%
\thanks{
\emph{Sicen Guo and Kuan-Hsun Chen are co-first authors.}}%
\thanks{
\emph{Corresponding author: Rui Fan.}}%
\thanks{Sicen Guo, Kuan-Hsun Chen, Ruiheng Wang and Yukki Hong are with the College of Electronic and Information Engineering, Tongji University, Shanghai 201804, China (e-mail: guosicen, champchen0320, 2450352, hongyvqi@tongji.edu.cn).}%
\thanks{Jiahang Li is with Peking University, Beijing, China (e-mail: jiahangli25@stu.pku.edu.cn).}%
\thanks{Xiaoyu Tang is with the School of Electronics and Information Engineering and Xingzhi College, South China Normal University, Shanwei, 516600, China (e-mail: tangxy@scnu.edu.cn).}%
\thanks{Wei Ye is with the College of Electronic and Information Engineering, Tongji University, Shanghai 201804, China. He is also with the Shanghai Innovation Institute, Shanghai 200231, China (e-mail: yew@tongji.edu.cn).}%
\thanks{Hanli Wang is with the College of Electronic and Information Engineering, the School of Computer Science and Technology, and the Key Laboratory of Embedded System and Service Computing (Ministry of Education), Tongji University, Shanghai 201804, China (e-mail: hanliwang@tongji.edu.cn).}%
\thanks{Rui Fan is with the College of Electronic and Information Engineering, Shanghai Institute of Intelligent Science and Technology, Shanghai Research Institute for Intelligent Autonomous Systems, Shanghai Key Laboratory of Intelligent Autonomous Systems, State Key Laboratory of Autonomous Intelligent Unmanned Systems, and Frontiers Science Center for Intelligent Autonomous Systems (Ministry of Education), Tongji University, Shanghai 201804, China (e-mail: rui.fan@ieee.org).
}%
}

\begin{document}


\etocdepthtag{mainmatter}
\begingroup
\maketitle
\normalem

\begin{abstract}
Open-vocabulary segmentation (OVS) aims to recognize and segment arbitrary categories beyond a predefined label set by leveraging large-scale vision-language models (VLMs). However, existing OVS frameworks suffer from severe performance degradation on tail and unseen categories due to the inherent class imbalance in training data and the boundary ambiguity of novel objects. To address these challenges, we propose \ourmethod, a framework that enhances zero-shot generalization through frequency, scale, and geometry calibration. Specifically, we first introduce the frequency-aware temperature scaler, which dynamically calibrates logit and loss scales based on class rarity to mitigate the confidence collapse of tail classes. Second, we propose the scale-aware temperature scaler, which adaptively rescales semantic confidence conditioned on object scale to balance the recognition of multi-scale instances. Third, we design the boundary-aware attention constraint module, which leverages geometric priors and VLMs to provide class-agnostic boundary cues, thereby sharpening object boundaries. Extensive experiments on multiple benchmarks show that \ourmethod exhibits strong performance, particularly on tail and unseen classes, while maintaining robust zero-shot generalization ability.
\end{abstract}


\section{Introduction}
\label{sec:intro}

\begin{figure}[t!]
\centering
\includegraphics[width=\linewidth]{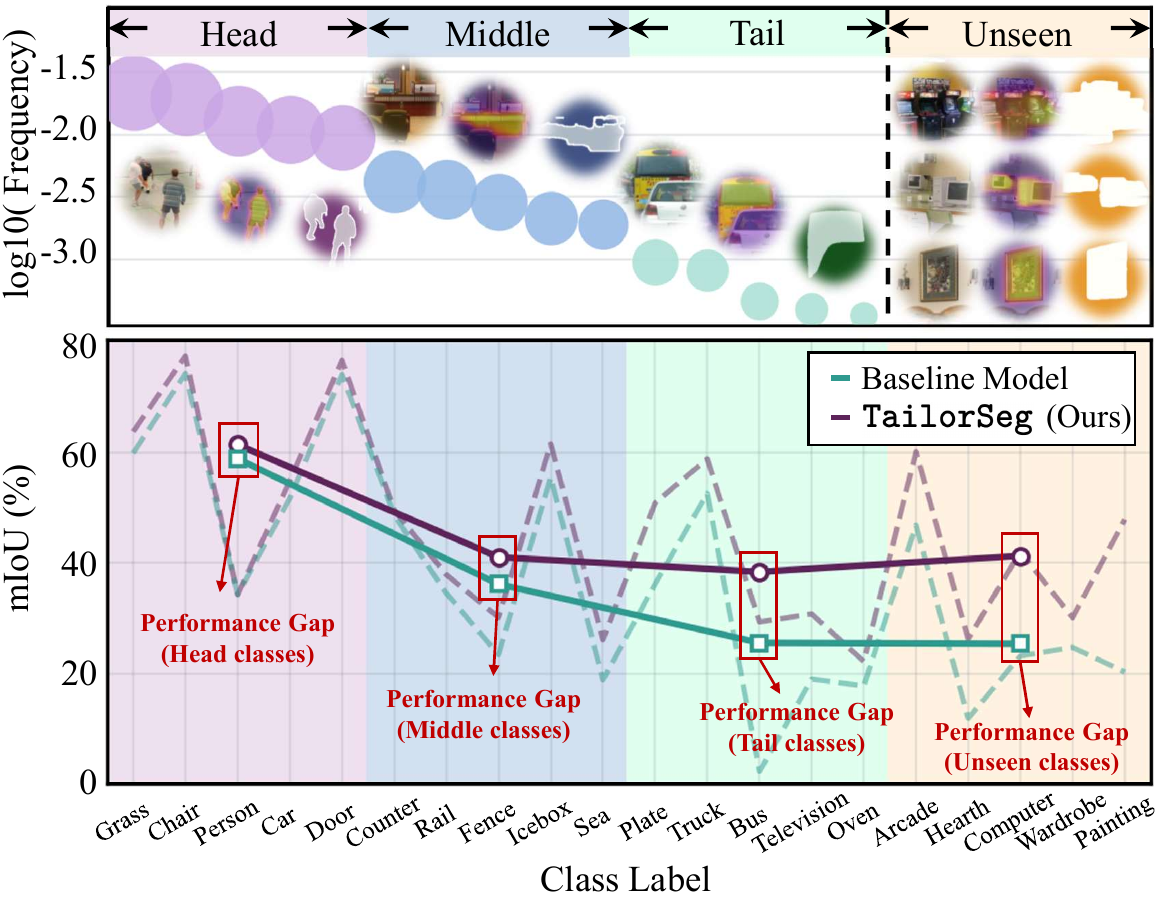}
\centering
\caption{Class-frequency statistics on the ADE20K-150 \cite{zhou2019semantic} dataset and the performance comparison between the baseline model (MAFT-Plus \cite{jiao2024collaborative}) and our proposed \ourmethod.}
\label{fig:intro}
\end{figure} 

Open-vocabulary segmentation (OVS) aims to assign semantic labels to image regions based on arbitrary textual queries, allowing models to generalize to previously unseen classes \cite{liu2024open, li2026exploring, shao2026excluding}. 
This capability is essential for real-world applications such as autonomous driving \cite{he2024sniffing, chen2025open} and robotic manipulation \cite{zhi2025closed}, where predefined categories are insufficient to cover the diversity of real scenes.

Recent advancements in OVS are primarily built upon vision language models (VLMs) \cite{radford2021learning, jia2021scaling, xu2024gba}, which exhibit impressive capabilities in zero-shot scenarios by aligning visual and textual representations in a shared embedding space \cite{luo2023segclip}. Recent works \cite{jiao2024collaborative, niu2025eov} have reformulated the image-level contrastive learning in VLMs as a pixel-level recognition problem by utilizing a class-agnostic mask proposal generator.
In this pipeline, OVS models rely on two coupled components: VLM-based generalization and proposal-based region localization.

However, as depicted in Fig. \ref{fig:intro}, existing methods suffer from severe performance degradation when confronted with rare or unseen categories, precisely the cases where zero-shot robustness is most needed.
Accordingly, this performance degradation reveals that improving zero-shot generalization in OVS presents two primary challenges: 
\ding{182} \textit{Semantic confidence suppression} occurs when high-frequency classes dominate logit scores due to pre-training data bias in VLMs \cite{lu2025variational} and a long-tailed distribution in OVS training data \cite{huang2024class}.
This imbalance causes rare classes to suffer from confidence collapse, making them prone to misclassification \cite{das2022supervised}.
\ding{183} \textit{Boundary ambiguity in predictions} arises when handling long-tailed or unseen classes, particularly for small-scale regions \cite{liu2025physically}. 

For objects with weak semantic signals, contextual features tend to blend with background regions, resulting in ambiguous boundary discrimination \cite{lan2024clearclip}.
Furthermore, the class-agnostic mask proposal generator is typically fine-tuned on a limited set of base classes, resulting in insufficient generalization to unseen structures and small-scale objects \cite{yu2023convolutions}. 
Without precise physical anchors, small unseen instances are often absorbed into nearby high-frequency masks or background, resulting in blurred boundaries.

In conventional segmentation tasks, researchers typically employ class rebalancing strategies \cite{he2022relieving} to solve the class imbalance problem \cite{gu2025dynamic}. 
However, explicitly fine-tuning a model on unseen or tail classes contradicts the fundamental zero-shot objective of OVS \cite{shi2023open}. Furthermore, such tuning irreparably disrupts the pre-trained vision–language alignment and risks catastrophic forgetting \cite{zhang2025targeted}.
Recent OVS methods attempt to alleviate this issue through classifier ensembling, where predictions from in-vocabulary and out-of-vocabulary classifiers are combined to balance closed-set accuracy and open-set generalization \cite{jiao2024collaborative}. Nevertheless, in-vocabulary predictions often dominate semantic confidence, causing these methods to remain biased toward seen classes and yield suboptimal performance. Crucially, existing models overlook a critical insight: robust segmentation of unseen or long-tail objects necessitates not only image-text alignment but also structural grounding to first infer object-level independence and calibrate semantic confidence for reliable category assignment.

To address these limitations, we introduce \ourmethod (see Fig. \ref{fig:framework}), a framework that enhances generalization capability by jointly improving category calibration and feature representation learning, thereby boosting segmentation performance on long-tail and unseen classes. 
\ding{182} We introduce the \textit{frequency-aware temperature scaler (FATS)}, which learns to map semantic embeddings to statistical rarity from training data and dynamically adjusts logit and loss scales to mitigate confidence collapse in tail classes. 
\ding{183} To alleviate boundary ambiguity in small-scale objects, we introduce the \textit{scale-aware temperature scaler (SATS)}. This design adaptively rescales logits conditioned on object size, balancing semantic confidence across different scales.
\ding{184} To enhance boundary discrimination, we introduce a \textit{boundary-aware attention constraint (BAAC)} module that leverages frozen vision foundation model (VFM) features and geometric boundaries to provide class-agnostic objectness cues, encouraging the separation of objects from the background.

In short, we establish a strong baseline tailored to mitigate class imbalance and alleviate boundary ambiguity in predictions. By frequency, scale, and geometry calibration, \ourmethod achieves outstanding performance across multiple benchmarks. We hope our study will inspire future research on addressing long-tailed distribution challenges in OVS.

\section{Related Work}
\label{sec:related_work}

\subsection{Long-Tail Distribution}
\label{sec:longtail}

In conventional closed-set settings, long-tailed distributions are often addressed by estimating training-set category frequencies \cite{caesar2018coco} for statistical re-balancing or compensation \cite{pan2021model}. However, this strategy is unsuitable for OVS as unseen-class frequencies are unavailable and may shift at inference time. In OVS, EBSeg \cite{shan2024open} solves this problem by integrating fully supervised image embeddings with frozen CLIP embeddings \cite{radford2021learning}, whereas SCAN \cite{liu2024open} calibrates in-vocabulary and domain-biased embeddings with generalized semantic priors from CLIP. However, these methods \cite{shan2024open,liu2024open} lack class-specific calibration and apply a global adjustment across all unseen classes, overlooking their severely imbalanced distribution.
Since the class frequencies of unseen classes are unavailable and may shift at inference time, dynamically correcting unseen-class bias remains largely underexplored. Thus, we present a unified OVS framework that integrates plug-and-play frequency calibration to mitigate class-specific imbalance.

\subsection{Open-Vocabulary Segmentation}
\label{sec:ovseg}

OVS leverages the zero-shot generalization in VLMs to segment categories beyond a predefined label set \cite{10684834, yang2026segcoi}. Recent methods mainly improve vision-language alignment for pixel-level recognition \cite{xie2024sed, cho2024cat, chng2026aligning} or class-agnostic mask generation for open-vocabulary localization \cite{yu2023zero, Lee_2025_CVPR}.
Specifically, SAN \cite{xu2023side} utilizes a side adapter to predict mask proposals and attention biases, whereas SED \cite{xie2024sed} improves dense prediction via early fusion of visual features and text embeddings. 
Despite these advances, existing OVS methods \cite{xu2023side, xie2024sed, yu2023zero, Lee_2025_CVPR} largely ignore the more severe class imbalance and boundary ambiguity problems. To address these issues, our method jointly considers class frequency, object scale, and geometric constraints to improve overall OVS performance.

\section{Methodology}
\label{sec:methodology}

\subsection{Overview}
\label{sec:overview}

\begin{figure*}[t!]
\centering
\includegraphics[width=\textwidth]{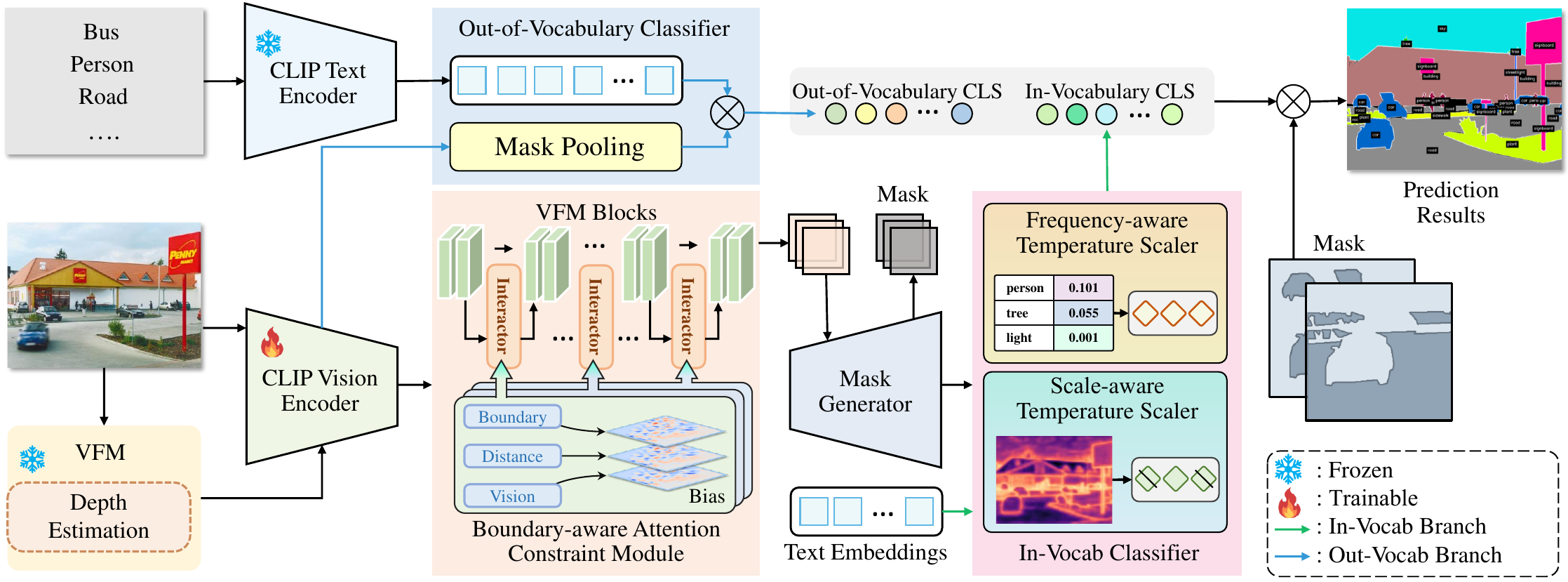}
\centering
\caption{An overview of our proposed \ourmethod architecture. \ourmethod integrates three complementary calibration modules into a mask-based segmentation framework. FATS and SATS calibrate semantic confidence at the class and mask-query levels, respectively, while BAAC integrates visual and geometric priors into multi-scale deformable attention to refine mask proposals.}
\label{fig:framework}
\end{figure*} 

As shown in Fig. \ref{fig:framework}, we propose \ourmethod, which improves the recognition of long-tail, unseen, and small-scale classes through logit and loss scaling while incorporating geometric boundary cues into attention aggregation to enhance object boundaries.
Given an RGB image $I^{R}\in\mathbb{R}^{H\times W\times 3}$, a corresponding depth image $I^{D}\in\mathbb{R}^{H\times W}$ from the VFM with the official depth generation head \cite{oquab2023dinov2}, and an open-vocabulary class set $\mathcal{C}=\{c_1,\ldots,c_K\}$, our goal is to predict a semantic segmentation map. We first encode class names using the CLIP text encoder, while feeding the RGB-D images into the vision encoders to extract a geometric-context feature pyramid $\mathcal{F}^G$.
The BAAC module then injects boundary-aware structural grounding into it, producing a heterogeneous feature pyramid $\mathcal{F}^{H}$ for class-agnostic mask generation.
Based on these mask queries, the in-vocabulary classifier predicts classification and mask logits. As illustrated in Fig. \ref{fig:temperature}, the calibrated in-vocabulary logits from the FATS and SATS modules are then fused with out-of-vocabulary logits to produce the final segmentation map. The following sections detail how FATS, SATS, and BAAC modules cooperate to address the challenges of class imbalance and boundary ambiguity. 

\subsection{Frequency-Aware Temperature Scaler}
\label{sec:freq_temp_calibration}

In OVS, unseen classes lack pre-computable training frequencies, making conventional frequency-based re-balancing strategies inapplicable \cite{ghiasi2022scaling}. Existing OVS calibration methods \cite{shan2024open,liu2024open} typically apply global adjustments to all unseen classes, neglecting the severe class-specific confidence imbalance. Consequently, model predictions tend to favor frequent or semantically dominant classes. To counter this frequency bias, we introduce the frequency-aware temperature scaler (FATS), which predicts class-specific temperatures from text embeddings, enabling adaptive calibration of in-vocabulary logits and more balanced semantic confidence across classes.

Let $K$ and $N$ denote the number of in-vocabulary classes and mask queries. We compute an empirical class-frequency vector $ \boldsymbol{f}=[f_1,\ldots,f_K]^\top\in\mathbb{R}^{K}$ from the training dataset, where $f_k\in(0,1)$ denotes the normalized occurrence frequency of the $k$-th class. To prevent numerical instability for extremely rare classes, we first truncate the empirical frequency vector $\boldsymbol{f}$ with a lower bound. The bounded frequencies $\hat{\boldsymbol{f}}$ are then mapped to the logarithmic space and standardized to yield a frequency-aware temperature vector $\boldsymbol{\tau}^{f}=[\tau_1^{f},\ldots,\tau_K^{f}]^\top\in\mathbb{R}^{K}$:
\begin{equation}
  \tau_k^{f} = \exp\left(-\alpha \frac{\mu-\log(\hat{f}_k)}{\theta}\right),
\end{equation}
where $\mu$ and $\theta$ are the mean and standard deviation of the log-frequency distribution. The parameter $\alpha$ controls the calibration strength, and ``$\exp$'' denotes the exponential function.
Let $\boldsymbol{E}=[\boldsymbol{e}_1,\ldots,\boldsymbol{e}_K]^\top$ denote the text embeddings, and the predicted frequency-aware temperature $\hat{\boldsymbol{\tau}}^{f}$ is obtained by  $\hat{\boldsymbol{\tau}}^{f}=\left(\mathcal{G}(\boldsymbol{E})\right)$. We supervise the prediction using the frequency-aware temperature vector $\boldsymbol{\tau}^{f}$ with a standard mean squared error (MSE) loss: $\mathcal{L}^f = \frac{1}{K} \|\boldsymbol{\tau}^{f} - \hat{\boldsymbol{\tau}}^{f}\|_2^2$.

Let $\boldsymbol{z}\in\mathbb{R}^{N\times (K+1)}$ denote the classification logits over $K$ semantic classes and an additional void class, where $z_{n,k}$ represents the logit for the $k$-th class predicted by the $n$-th mask query. The calibrated logits $\hat{\boldsymbol{z}}$ are formulated as:
\begin{equation}
      \hat{z}_{n,k}=\frac{z_{n,k}}{\hat{\tau}^{f}_{k}},\ k=1,\ldots,K;
      \quad
      \hat{z}_{n,K+1}=z_{n,K+1}.
  \end{equation}
This semantic-only calibration keeps the void logit unchanged and increases the relative responses of tail classes while suppressing overconfident head-class logits, thereby improving the confidence balance across semantic classes. To further balance the optimization signal, we calibrate the class-wise loss terms by the weight $\boldsymbol{w}^{f}\in\mathbb{R}^{K+1}$:
\begin{equation}
      w^{f}_k = \frac{ \frac{1}{\hat{\tau}^{f}_{k}} }{ \frac{1}{K} \sum_{j=1}^{K} \frac{1}{\hat{\tau}^{f}_{j}} },
      \ k=1,\ldots,K;
      \quad
      w^{f}_{K+1}=1.
  \end{equation}
Let $\boldsymbol{y}\in\{0,1\}^{N\times (K+1)}$ be the one-hot class label for the mask queries. The calibrated loss term $
\mathcal{L}'$ is computed as:
\begin{equation}
  \mathcal{L}^{\mathrm{ce}}_{n,k}
  =
  -
  y_{n,k}
  \log
  \frac{
  \exp(\hat{z}_{n,k})
  }{
  \sum_{j=1}^{K+1}\exp(\hat{z}_{n,j})
  }.
\end{equation}
\begin{equation}
  \mathcal{L}'
  =
  \frac{1}{|\Omega|}
  \sum_{n\in\Omega}
  \sum_{k=1}^{K+1}
  \left(w^{f}_k
  \cdot
  \mathcal{L}^{\mathrm{ce}}_{n,k}\right).
\end{equation}
where $\mathcal{L}^{\mathrm{ce}}_{n,k}$ denotes the cross-entropy loss term of the $k$-th class associated with the $n$-th mask query and $\Omega$ denotes the set of mask-query indices. During inference, the learned FATS module predicts frequency-aware temperature $\hat{\tau}^{f}_k$ from CLIP text embeddings, extrapolating calibration from seen labels to unseen concepts without requiring pre-computed class frequencies.

\subsection{Scale-Aware Temperature Scaler}
\label{sec:area_spatial_calibration}

Beyond statistical frequency bias, OVS models also suffer from scale-induced confidence imbalance \cite{liang2023open}. Small or distant objects occupy limited pixel regions and therefore tend to produce weak activation responses, whereas large foreground objects and dominant background regions often yield disproportionately high logit scores. Consequently, standard architectures often misclassify small instances or merge them into neighboring masks. However, directly aggregating and calibrating mask probabilities may amplify this bias by counting scattered noisy fragments as valid regions. Thus, we introduce a scale-aware temperature scaler (SATS) with local spatial coherence, emphasizing mask regions with strong spatial coherence while suppressing isolated fragments.

\begin{figure*}[t!]
\centering
\includegraphics[width=\textwidth]{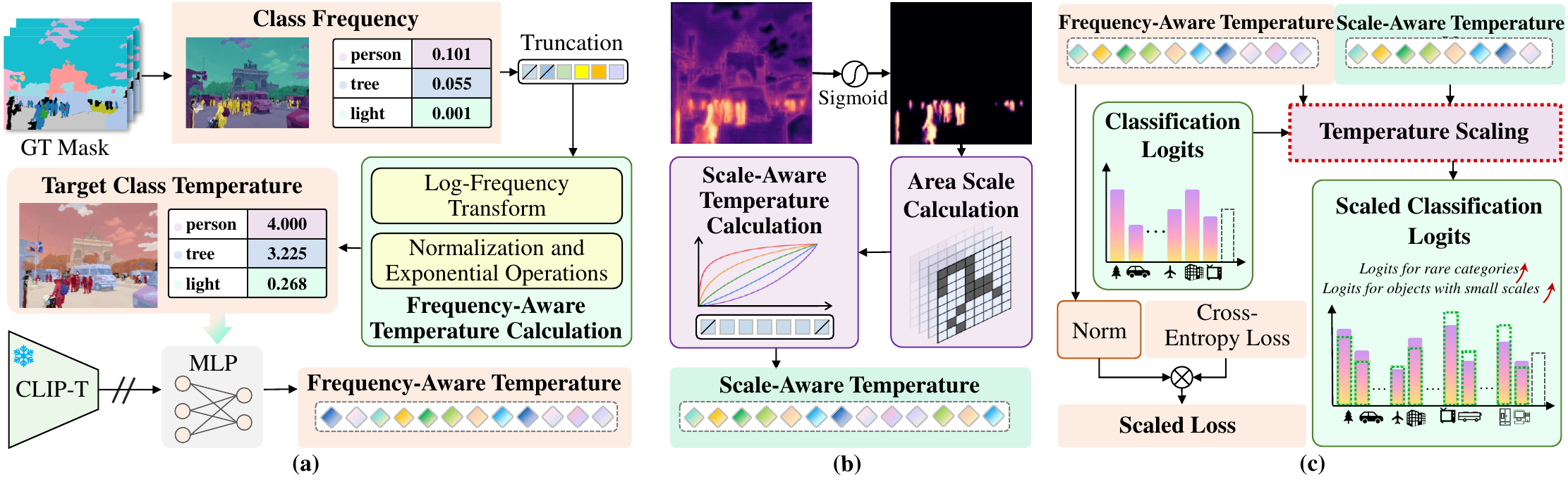}
\centering
\caption{Overview of the (a) FATS and (b) SATS modules. (c): Temperatures jointly calibrate logits and losses to alleviate tail-class and scale-induced bias.}
\label{fig:temperature}
\end{figure*}

Given the predicted mask logits $\boldsymbol{M} \in \mathbb{R}^{N \times H \times W}$, we first convert them into mask probabilities via a sigmoid activation $\sigma(\cdot)$ and then calculate their local spatial coherence map $\boldsymbol{C}$:
\begin{equation}
C_{n,i,j}
=
\frac{1}{p}
\sum_{(u,v)\in \psi_{i,j}}
\sigma(M_{n,u,v}),
\end{equation}
where $\psi_{i,j}$ denotes the coordinate set of spatial locations within a local window ($5 \times 5$) centered at $(i,j)$, and $p$ denotes the total number of this coordinate set. The spatial coherence weight $\boldsymbol{a}$ is then estimated as follows:
\begin{equation}
a_n
=
\frac{1}{H \times W}
\sum_{i=1}^{H}
\sum_{j=1}^{W}
\sigma(M_{n,i,j}) C_{n,i,j}.
\end{equation}
For the $n$-th query, to construct a stable scale-aware temperature $\boldsymbol{\tau}^s$, we apply power-law scaling to the normalized spatial coherence weight $\hat{\boldsymbol{a}}$ and clamp the result to prevent the area prior from dominating the attention distribution:
\begin{equation}
\tau^s_n
=
\text{Clamp}
\left(
\hat{a}_n^\gamma,
T_{\min},
T_{\max}
\right).
\end{equation}
where $\gamma$ controls the smoothness of the power-law scaling, and $T_{\min}, T_{\max}$ are the lower and upper bounds used for clamping.
Then, the scale-aware temperature $\boldsymbol{\tau}^s$ is integrated into the decoding process to refine the final predictions. Specifically, we scale the calibrated classification logits as:
\begin{equation}
\hat{z}'_{n,k}
=
\frac{\hat{z}_{n,k}}{\tau^s_n}.
\end{equation}
This calibration balances confidence across spatial scales, reducing the dominance of large masks with strong spatial coherence while avoiding overamplification from fragmented noisy regions.

\begin{table*}[t]
    \centering
    \settablefont
    \setlength{\tabcolsep}{8.8pt}
    \caption{
        Comparisons with state-of-the-art methods on various datasets.
        ``LN'' denotes the Localized Narratives dataset
        \cite{pont2020connecting}. $\dagger$ denotes the
        retrained version of the model on the full COCO-Stuff \cite{caesar2018coco} dataset. The best results are highlighted in \textbf{bold}.
    }
    \label{tab:sota}
    \begin{tabular}{l|c|c|c|cccccc}
        \toprule[1pt]
        \rowcolor[HTML]{F2F2F2}
        Model & VLM & Training Dataset & Additional Dataset
        & A-847 & PC-459 & A-150 & PC-59 & PAS-20 & PAS-21 \\
        \hline
        \hline



        LSeg \cite{li2022language}
        & ViT-B & PASCAL VOC-15 & \ding{55} & - & - & - & - & 47.4 & - \\

        LSeg+ \cite{ghiasi2022scaling}
        & ALIGN & COCO-Stuff & \ding{55} & 2.5 & 5.2 & 13.0 & 36.0 & - & 59.0 \\

        ZegFormer \cite{ding2022decoupling}
        & ViT-B & COCO-Stuff-156 & \ding{55} & 4.9 & 9.1 & 16.9 & 42.8 & 86.2 & 62.7 \\

        ZegFormer$\dagger$ \cite{ding2022decoupling}
        & ViT-B & COCO-Stuff & \ding{55} & 5.6 & 10.4 & 18.0 & 45.5 & 89.5 & 65.5 \\

        ZSseg \cite{xu2022simple}
        & ViT-B & COCO-Stuff & \ding{55} & 7.0 & - & 20.5 & 47.7 & 88.4 & - \\

        OpenSeg \cite{ghiasi2022scaling}
        & ALIGN & COCO Panoptic+LN & \ding{51} & 4.4 & 7.9 & 17.5 & 40.1 & - & 63.8 \\

        OVSeg \cite{liang2023open}
        & ViT-B & COCO-Stuff+Caption & \ding{51} & 7.1 & 11.0 & 24.8 & 53.3 & 92.6 & - \\

        ZegCLIP \cite{zhou2023zegclip}
        & ViT-B & COCO-Stuff-156 & \ding{55} & - & - & - & 41.2 & 93.6 & - \\

        SAN \cite{xu2023side}
        & ViT-B & COCO-Stuff & \ding{55} & 10.1 & 12.6 & 27.5 & 53.8 & 94.0 & - \\




        MAFT-Plus \cite{jiao2024collaborative}
        & ConvNeXt-B & COCO-Stuff & \ding{55} & 13.2 & 14.2 & 33.6 & 55.9 & 93.9 & - \\


        EOV-Seg (S) \cite{niu2025eov}
        & ResNet50 & COCO Panoptic & \ding{55} & 6.6 & 11.5 & 21.9 & 46.0 & 87.2 & - \\

        EOV-Seg (M) \cite{niu2025eov}
        & ResNet50x4 & COCO Panoptic & \ding{55} & 7.8 & 12.2 & 25.5 & 51.8 & 91.2 & - \\

        ELSE-Net \cite{zhao2025excluding}
        & ViT-B & COCO-Stuff & \ding{55} & 10.3 & - & 27.9 & 54.3 & 95.1 & - \\

        OPMapper \cite{wangopmapper}
        & ViT-B & COCO-Stuff & \ding{55} & - & - & 31.3 & 56.2 & 94.0 & 74.8 \\

        \rowcolor[HTML]{E1FCF8}
        \ourmethod (ours)
        & ConvNeXt-B & COCO-Stuff & \ding{55}
        & \textbf{14.4} & \textbf{19.7} & \textbf{35.8}
        & \textbf{59.1} & \textbf{95.6} & \textbf{82.4} \\

        \hline

        LSeg \cite{li2022language}
        & ViT-L & PASCAL VOC-15 & \ding{55} & - & - & - & - & 52.3 & - \\

        OpenSeg \cite{ghiasi2022scaling}
        & ALIGN & COCO Panoptic+LN & \ding{51} & 8.1 & 11.5 & 26.4 & 44.8 & 70.2 & - \\

        OVSeg \cite{liang2023open}
        & ViT-L & COCO-Stuff+Caption & \ding{51} & 9.0 & 12.4 & 29.6 & 55.7 & 94.5 & - \\


        ODISE \cite{xu2023open}
        & ViT-L & COCO-Stuff & \ding{55} & 11.1 & 14.5 & 29.9 & 57.3 & - & - \\

        FC-CLIP \cite{yu2023convolutions}
        & ConvNeXt-L & COCO Panoptic & \ding{55} & 14.8 & 18.2 & 34.1 & 58.4 & 95.4 & 81.8 \\

        SAN \cite{xu2023side}
        & ViT-L & COCO-Stuff & \ding{55} & 12.4 & 15.7 & 32.1 & 57.7 & 94.6 & - \\

        MAFT \cite{jiao2023learning}
        & ViT-L & COCO-Stuff & \ding{55} & 12.7 & 16.2 & 33.0 & 59.0 & 92.1 & - \\





        MAFT-Plus\cite{jiao2024collaborative}
        & ConvNeXt-L & COCO-Stuff & \ding{55} & 15.1 & 21.6 & 36.1 & 59.4 & \textbf{96.5} & - \\

        EOV-Seg (L) \cite{niu2025eov}
        & ConvNeXt-L & COCO Panoptic & \ding{55} & 12.8 & 16.8 & 32.1 & 56.9 & 94.8 & - \\



        \rowcolor[HTML]{E1FCF8}
        \ourmethod (ours)
        & ConvNeXt-L & COCO-Stuff & \ding{55}
        & \textbf{15.8} & \textbf{21.9} & \textbf{37.7}
        & \textbf{60.2} & 95.9 & \textbf{84.1} \\

        \bottomrule[1pt]
    \end{tabular}
\end{table*}

\subsection{Boundary-Aware Attention Constraint}
\label{sec:bound_attn_constraint}

Recent OVS methods incorporate mask-guided attention biases to adapt CLIP for proposal-level recognition \cite{jiao2023learning,xu2023side}. SAN \cite{xu2023side} predicts proposal-specific attention biases and injects them into CLIP self-attention, while MAFT \cite{jiao2023learning} applies proposal masks as attention masks in the CLIP image encoder to reduce background interference. However, these methods mainly treat the bias as a recognition aid within existing OVS architectures rather than as an explicit geometric constraint. To address this limitation, we propose a boundary-aware attention constraint module that enhances CLIP visual features by leveraging the profound prior knowledge of the VFM and the boundary-aware attention biases to improve geometric awareness and boundary precision.
The BAAC module takes a geometric-context feature pyramid $\mathcal{F}^{G}=\{\boldsymbol{F}^{G}_{1}, \boldsymbol{F}^{G}_{2}, \boldsymbol{F}^{G}_{3}\}$ from the CLIP vision encoder as input, where each feature map $\boldsymbol{F}_{t}^G \in \mathbb{R}^{C \times \frac{H}{2^{t+2}} \times \frac{W}{2^{t+2}}}$ corresponds to a different spatial scale.
Then, we flatten and concatenate them to construct a heterogeneous geometric feature $\boldsymbol{F}^{H} \in \mathbb{R}^{\left(\sum_{t=1}^{3} \frac{HW}{2^{2(t+2)}}\right) \times C}$.
To further enrich the geometric context, average pooling is applied to $\boldsymbol{F}_{3}^{G}$ to obtain $\boldsymbol{F}_{4}^{G} \in \mathbb{R}^{C \times \frac{H}{64} \times \frac{W}{64}}$.
In parallel, we employ a VFM \cite{oquab2023dinov2} to extract vision features $\boldsymbol{F}^{V}_t \in \mathbb{R}^{C \times \frac{H}{16} \times \frac{W}{16}}$, where the VFM is divided into four stages and $\boldsymbol{F}^{V}_{t}$ denotes the feature from the $t$-th stage. At each stage, the BAAC module constructs a boundary-aware attention bias from features $\boldsymbol{F}^{G,V}_{t}$ and injects it into a cross-attention module to guide interactions between the heterogeneous geometric feature $\boldsymbol{F}^{H}$ and the VFM feature $\boldsymbol{F}^{V}_{t}$.

\paragraph{\textbf{Boundary-Aware Bias Generator}}
\label{sec:bias_generator}

Given a geometric-context feature $\boldsymbol{F}_{t}^G$, we first project it into a single-channel geometric response $\boldsymbol{G}_{t}\in \mathbb{R}^{1 \times \frac{H}{2^{(t+2)}} \times \frac{W}{2^{(t+2)}}}$ via a convolutional layer and then derive two complementary priors from it.
The distance prior $\boldsymbol{D}_{t}$ is obtained by normalizing $\boldsymbol{G}_{t}$.
To obtain the boundary prior, we apply fixed Sobel filters to $\boldsymbol{G}_{t}$ along the horizontal and vertical directions, which are then fused and normalized into a boundary response $\boldsymbol{B}_{t}\in \mathbb{R}^{1 \times \frac{H}{2^{(t+2)}}\times \frac{W}{2^{(t+2)}}}$. 
To adaptively integrate the vision, distance, and boundary priors, we concatenate them alongside two learnable scalar weights $w^D$ and $w^B$, yielding the raw boundary-aware bias $\boldsymbol{\Delta}_t\in \mathbb{R}^{\frac{HW}{16^2}\times (C+2)}$:
\begin{equation}
    \boldsymbol{\Delta}_t
    =
    \operatorname{Concat}\big(
    \boldsymbol{F}^{V}_{t},
    w^D\phi(\boldsymbol{D}_{t}),
    w^B\phi(\boldsymbol{B}_{t})
    \big),
\end{equation}
where $\phi(\cdot)$ denotes the interpolation and flattening operation. It is then mapped to the attention-bias space through a linear projection and scaled by a fixed parameter $\beta$, producing the final boundary-aware attention bias $\hat{\boldsymbol{\Delta}}_{t}\in
\mathbb{R}^{\frac{HW}{16^2}\times A}$, where $A=N_h\times N_l\times N_p$, and $N_{h,l,p}$ denotes the number of attention heads, feature levels, and sampling points in the multi-scale deformable attention mechanism \cite{zhu2020deformable}. By integrating geometric and semantic cues, the boundary-aware attention bias 
$\hat{\boldsymbol{\Delta}}_{t}$ enhances boundary perception while preserving the original semantically aligned context.

\paragraph{\textbf{Geometry-Guided Feature Injector}}
To exploit the bias, we introduce a geometry-guided injector that injects heterogeneous geometric features $\boldsymbol{F}^{H}$ into the VFM. Through bias calibration, it provides class-agnostic structural grounding and enhances fine-grained boundary perception while preserving semantic alignment and generalization.
Specifically, at each stage, the vision features $\boldsymbol{F}^{V}_{t+1}$ are updated by boundary-aware cross-attention: 
\begin{equation}
    \boldsymbol{F}^{V}_{t+1} = \mathrm{MSDeformAttn}\left(\boldsymbol{F}_{t}^{V},\boldsymbol{F}^{H},\hat{\boldsymbol{\Delta}}_{t}\right),
\end{equation}
where $\mathrm{MSDeformAttn}$ denotes the multi-scale deformable attention operation. $\hat{\boldsymbol{\Delta}}_{t}$ is matched with the deformable attention logits and is added to these sparse logits before softmax normalization.
Notably, this design introduces boundary-aware geometric constraints directly into the attention computation, enabling the model to refine object boundaries with minimal disruption to the semantic representation space.

\section{Experiments}
\label{sec:experiments}

\begin{table*}[t]
  \centering
  \settablefont
  \setlength{\tabcolsep}{5.8pt}
  \caption{Comprehensive per-class ablation study of the proposed modules.} 
  \label{tab:per-class ablation}
  {
  \newcolumntype{C}[1]{>{\centering\arraybackslash}p{#1}}
  \begin{tabular}{ccc | C{0.7cm}C{0.7cm} | C{0.7cm}C{0.7cm} | C{0.7cm}C{0.7cm} | cccccccccc |c}
  \toprule[1pt] 
    \rowcolor[HTML]{F2F2F2}
    \multicolumn{3}{c|}{Modules} &
    \multicolumn{2}{c|}{Head class} &
    \multicolumn{2}{c|}{Middle class} &
    \multicolumn{2}{c|}{Tail class} &
    \multicolumn{10}{c|}{Unseen class}  \\
    \cline{1-19} 
    \rotatebox[origin=c]{90}{FATS} &
    \rotatebox[origin=c]{90}{SATS} &
    \rotatebox[origin=c]{90}{BAAC} &
    \rotatebox[origin=c]{90}{Road} & \rotatebox[origin=c]{90}{Cabinet} &
    \rotatebox[origin=c]{90}{Sand} & \rotatebox[origin=c]{90}{Sea} &
    \rotatebox[origin=c]{90}{Bench} & \rotatebox[origin=c]{90}{Apparel} &
    \rotatebox[origin=c]{90}{Radiator} & \rotatebox[origin=c]{90}{Painting} & \rotatebox[origin=c]{90}{Runway} & \rotatebox[origin=c]{90}{Escalator} & \rotatebox[origin=c]{90}{Fireplace} & \rotatebox[origin=c]{90}{ Light
    Bulb } & \rotatebox[origin=c]{90}{Sculpture} & \rotatebox[origin=c]{90}{Awning} & \rotatebox[origin=c]{90}{Armchair} & \rotatebox[origin=c]{90}
    {Streetlight} &
    \multirow{1}{*}[1.5em]{\rotatebox[origin=c]{90}{mIoU}} \\
    \hline
    \hline
    
    & & & 76.4 & 57.4 & 53.2 & 48.6 & 34.4 & 7.6 & 52.7 & 46.8 & 29.8 & 36.4 & 23.2 & 29.6 & 19.0 & 9.0 & 36.7  & 4.4 & 33.6 \\ 
    \checkmark & & & 77.1 & 57.8 & 53.6 & 47.3 & 42.9 & 12.2 & 53.7 & 51.9 & 53.0 & 37.9 & 39.5 & 26.3 & 25.7 & 9.3 & 43.7  & 4.8 & 35.0
    \\
    & \checkmark & & 76.4 & 57.6 & 52.8 & 48.6 & 43.6 & 10.9 & 57.6 & 50.0 & 52.7 & 45.2 & 28.8 & 28.1 & 23.1 & 7.2 & 41.5 & 3.6  & 35.0
    \\
    & & \checkmark & 76.3 & 57.4 & 55.5 & 48.7 & 38.4 & 10.5 & 53.2 & 49.8 & 52.9 & 37.4 & 33.0 & 28.5 & 23.9 & 8.0 & 43.6& 4.4 & 34.9
    \\
    \checkmark & \checkmark & & 76.3 & 56.9 & 51.8 & 46.6 & 42.9 & 10.6 & 56.1 & 50.1 & 53.2 & 37.6 & 34.6 & 29.9 & 24.4 & 9.2 & 42.6& 4.7 & 35.3 \\
    \checkmark & & \checkmark & 76.9 & 57.7 & 52.1 & 46.5 & 41.0 & 9.9 & 53.9 & 43.1 & 52.8 & 36.6 & 35.6 & 30.0 & 24.7 & 9.2 & 41.4 & 6.9 & 35.3 \\
    & \checkmark & \checkmark & 77.8 & 57.7 & 51.4 & 50.4 & 44.8 & 14.2 & 56.3 & 48.9 & 53.0 & 39.9 & 38.5 & 30.5 & 25.9 & 8.5 & 44.0 & 3.8 & 35.4 \\    
    \rowcolor[HTML]{E1FCF8}
    \checkmark & \checkmark & \checkmark & 78.0 & 58.5 & 55.9 & 49.5 & 42.6 & 11.0 & 61.9 & 60.1 & 55.8 & 45.2 & 42.0 & 30.4 & 26.3 & 11.0 & 44.1 & 10.0  & \textbf{35.8} \\
    \bottomrule[1pt]
    \end{tabular}
}
\end{table*}

\subsection{Experimental Setups}
\label{sec:exp}

Following prior works \cite{liang2023open, yu2023convolutions, jiao2024collaborative}, we train \ourmethod on the COCO-Stuff \cite{caesar2018coco} dataset and test it on six benchmarks: A-847 and A-150 of the ADE20K \cite{zhou2019semantic} dataset, PC-459 and PC-59 of the Pascal-Context \cite{mottaghi2014role} dataset, as well as PAS-20 and PAS-21 of the Pascal-VOC \cite{everingham2010pascal} dataset.

We use MAFT-Plus \cite{jiao2024collaborative} as our baseline, with DINOv2 ViT-B, -L \cite{oquab2023dinov2} as VFMs and CLIP ConvNeXt-B, -L \cite{radford2021learning} as VLMs. The entire model undergoes training for 80K iterations with a batch size of four on a single NVIDIA RTX PRO 6000 Blackwell GPU. We adopt the AdamW optimizer with an initial learning rate of $1 \times 10^{-4}$ and a weight decay of $2 \times 10^{-5}$. Following standard protocols \cite{jiao2024collaborative}, we report the mean Intersection-over-Union (mIoU) metric to evaluate OVS performance. We also present readers with additional details of the network architecture, training strategy, and data augmentation in the supplementary material.

\subsection{Comparisons with State-of-the-art Methods}
\label{sec:sota}

As shown in Table \ref{tab:sota}, we make thorough comparisons between \ourmethod and representative state-of-the-art (SoTA) methods. 
Under the base VLM configuration, \ourmethod consistently achieves the best performance across all six datasets. Notably, \ourmethod achieves improvements of $2.2\%$, $3.2\%$, and $1.7\%$ in terms of mIoU compared to the baseline model on the A-150, PC-59, and PAS-20 datasets, respectively. These results highlight the robustness and generalization of our framework in handling the OVS task with varying numbers of classes and levels of scene complexity.
Under the large VLM configuration, \ourmethod also obtains competitive results and achieves the best performance on the A-847, PC-459, A-150, PC-59, and PAS-21 datasets. 
However, it is slightly inferior on the PAS-20 \cite{everingham2010pascal} dataset. This may be attributed to the fact that the PAS-20 \cite{everingham2010pascal} dataset mainly consists of only 20 common object categories with a less evident long-tail distribution, where large-scale baselines may already approach saturated performance. Nevertheless, \ourmethod remains highly competitive, providing a robust balance across datasets of varying scales and complexity.

\subsection{Ablation Study}
\label{sec:abla}

\paragraph{\textbf{Component-wise ablations}}
As shown in Table \ref{tab:per-class ablation}, the FATS, SATS, and BAAC modules each independently improve the performance over the baseline model. Furthermore, the class-wise results show that FATS is particularly beneficial for unseen-class segmentation, improving the IoU of the unseen class ``Runway'' by 23.2\%. This improvement highlights its effectiveness in class-adaptive logit calibration and confidence balancing. Notably, the best performance is achieved by integrating all three modules, demonstrating the complementary effects of our three contributions.

\begin{table}[!t]
\centering
\settablefont
\caption{Ablation study of different FATS designs.}
\label{tab:frequency_construction}
\setlength{\tabcolsep}{14.9pt}
\begin{tabular}{c|ccc}
        \toprule
        \rowcolor[HTML]{F2F2F2}
        Frequency Construction
            & A-150 & A-847 & PC-459 \\
        \hline\hline
        Raw Frequency
            & 34.1 & 13.9 & 14.2 \\
        Selective Frequency
            & 34.7 & 14.1 & 14.2 \\
        \rowcolor[HTML]{E1FCF8}
        MLP-Based Frequency
            & \textbf{35.0}
            & \textbf{14.2}
            & \textbf{14.5} \\
        \bottomrule
    \end{tabular}
\end{table}

\begin{figure}[!t]
\centering
\includegraphics[width=0.89\linewidth]{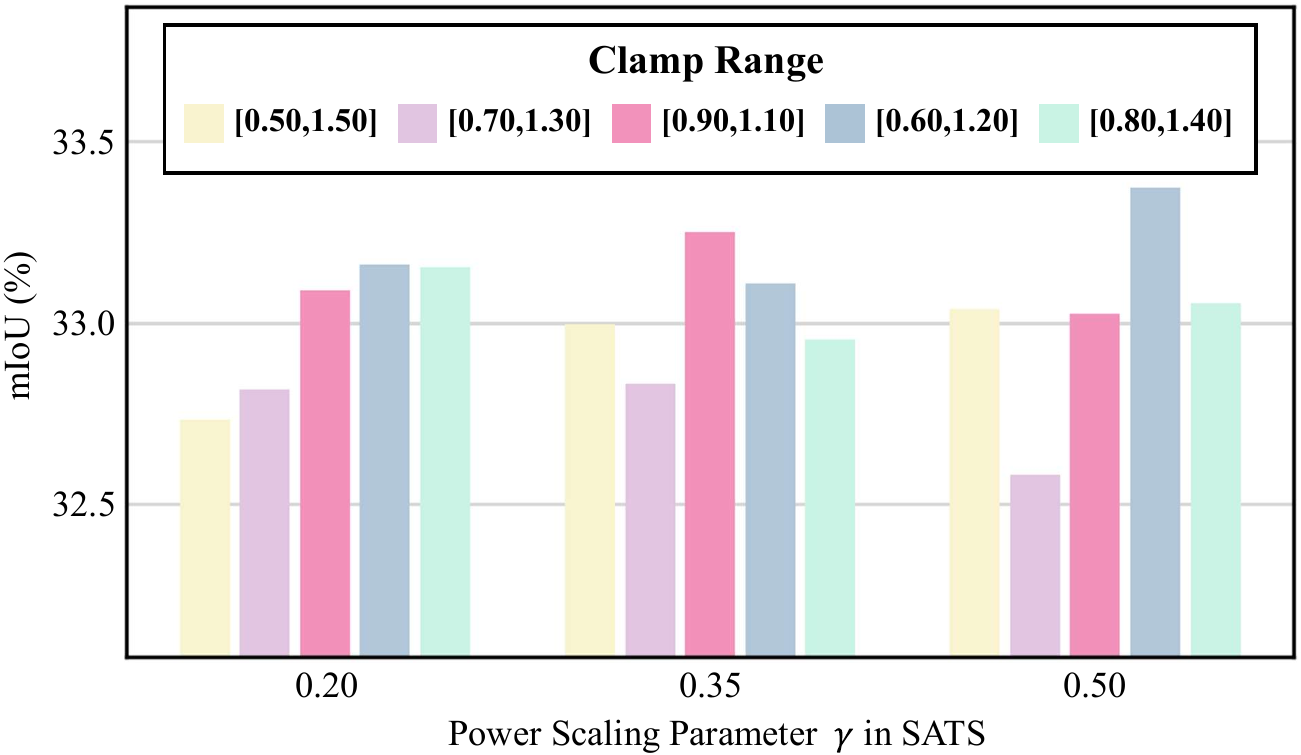}
\caption{Power scaling parameter optimization for the SATS module.}
\label{fig:area_parameter}
\end{figure}

\paragraph{\textbf{Effect of Frequency-Aware Temperature Scaler}}
\label{sec:abla_prompt}

Table \ref{tab:frequency_construction} compares three designs for the FATS module: (a) raw frequency, which directly utilizes the statistical frequencies estimated from the training set; (b) selective frequency, which uses frequency-derived temperatures for seen classes and MLP-predicted temperatures for unseen classes; (c) MLP-based frequency, which predicts class-specific temperatures from text embeddings for all classes using an MLP. By dynamically refining the frequency-aware temperature for unseen classes, the MLP-based frequency design consistently outperforms the alternatives across multiple benchmarks. 
Unexpectedly, the hybrid selective frequency strategy performs worse than the pure MLP-based frequency. We speculate that MLP implicitly captures latent semantic–frequency dependencies from the global distribution, yielding smoother and more effective calibration even for seen classes, outperforming the raw frequency design.

\begin{figure*}[t!]
\centering
\includegraphics[width=0.99\textwidth]{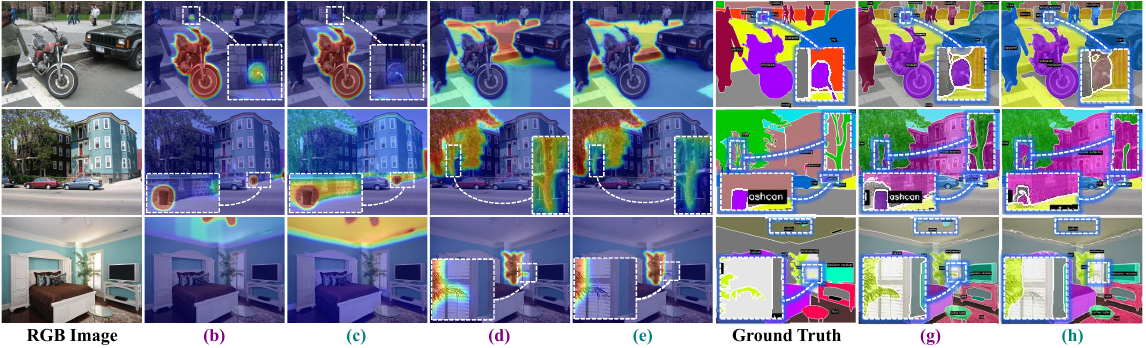}
\centering
\caption{Qualitative comparisons between our proposed \ourmethod and the baseline model. \textcolor{violet}{(b)}, \textcolor{violet}{(d)}, and \textcolor{violet}{(g)} represent the prediction probabilities and segmentation results of \ourmethod, while \textcolor{teal}{(c)}, \textcolor{teal}{(e)}, and \textcolor{teal}{(h)} show the corresponding outputs from the baseline model. From top to bottom, \textcolor{violet}{(b)} and \textcolor{teal}{(c)} illustrate categories of ``motorbike'', ``ashcan'', and ``ceiling fan'', while \textcolor{violet}{(d)} and \textcolor{teal}{(e)} illustrate categories of ``sidewalk'', ``tree'', and ``plant'', respectively.}
\label{fig:Visualization}
\end{figure*} 

\begin{figure}[t]
\centering
\includegraphics[width=\columnwidth]{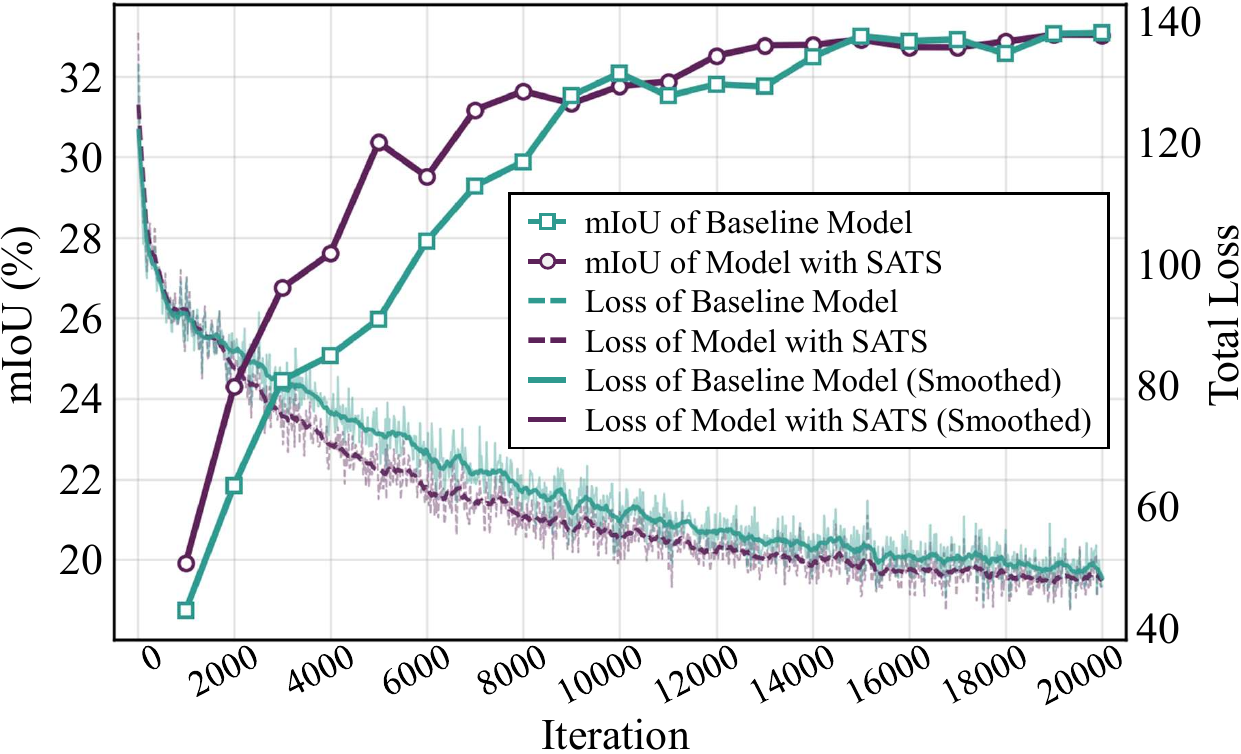}
\caption{Comparison of mIoU and loss convergence between the baseline and the model with the SATS module.}
\label{fig:SATS_vs_baseline}
\end{figure}

\paragraph{\textbf{Effect of Scale-Aware Temperature Scaler}}

We compare the mIoU and loss convergence of the baseline and the model with the SATS module. As shown in Fig. \ref{fig:SATS_vs_baseline}, SATS accelerates convergence in both mIoU and training loss by mitigating scale-induced confidence imbalance through adaptive temperature calibration. We further analyze the parameter optimization in Fig. \ref{fig:area_parameter}. The best performance is achieved when the temperature is clamped to [0.60, 1.20] and $\gamma=0.5$, as this asymmetric set enhances small-object confidence without oversuppressing large regions. Per-category pixel statistics illustrating class-wise scale imbalance are provided in the supplementary material.

\paragraph{\textbf{Effect of Boundary-Aware Attention Constraint}}

\begin{figure}[t!]
\centering
\includegraphics[width=0.48\textwidth]{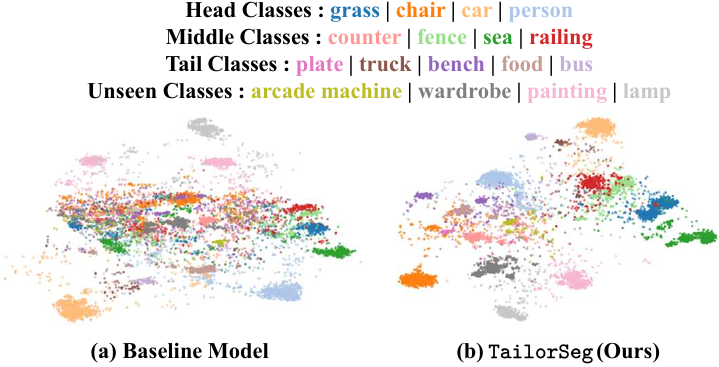}
\centering
\caption{t-SNE \cite{van2008visualizing} illustrations of image embeddings from the baseline model and \ourmethod.}
\label{fig:tsne}
\end{figure}

\begin{table}[!t]
\centering
\settablefont
\caption{Comparison of BAAC variants trained for 20K iterations on the A-150 \cite{zhou2019semantic} dataset.}
\label{tab:abla_priors}
\setlength{\tabcolsep}{13.6pt}

\begin{tabular}{ccc|c}
        \toprule
        \rowcolor[HTML]{F2F2F2}
        \makecell{Vision Prior}
        & \makecell{Boundary Prior}
        & \makecell{Distance Prior}
        & A-150 \\
        \hline\hline
                   &            &            & 31.6 \\
        \checkmark &            &            & 32.0 \\
                   & \checkmark &            & 32.3 \\
                   &            & \checkmark & 32.1 \\
        \checkmark & \checkmark &            & 32.2 \\
        \checkmark &            & \checkmark & 32.2 \\
                   & \checkmark & \checkmark & 32.4 \\
        \rowcolor[HTML]{E1FCF8}
        \checkmark & \checkmark & \checkmark & \textbf{32.7} \\
        \bottomrule
    \end{tabular}
\end{table}

Table \ref{tab:abla_priors} further evaluates our BAAC module under different prior settings, showing that removing any single prior from the final setting decreases by 0.3-0.5\% in mIoU. This degradation suggests that vision, boundary, and distance priors contribute complementary attention biases, collectively improving geometry-aware boundary calibration. To further complement these results, additional ablations on the scaling hyperparameter $\beta$ are presented in the supplementary material.

\subsection{Qualitative Study}
\label{sec:quality}

We also provide a qualitative comparison between our proposed \ourmethod and the baseline model. As depicted in Figs. \ref{fig:Visualization}\textcolor{violet}{(b)}, \textcolor{teal}{(c)}, \textcolor{violet}{(d)}, and \textcolor{teal}{(e)}, \ourmethod produces more confident predictions and precise boundaries, especially for small objects such as motorbike side mirrors and distant trash cans. This advantage is further observed for ``plants'' in Fig. \ref{fig:Visualization}\textcolor{violet}{(g)} and \textcolor{teal}{(h)}, where sharper and more accurate boundaries demonstrate the effectiveness of boundary-aware calibration. These qualitative comparisons demonstrate that \ourmethod improves the model in terms of both semantic confidence and boundary blurring, thereby validating the motivation outlined in Sect. \ref{sec:intro}. Additional qualitative results and failure cases are provided in the supplementary material.

Fig. \ref{fig:tsne} presents the t-SNE \cite{van2008visualizing} visualization of image embeddings. As observed, the baseline model fails to form well-separated class-wise clusters, whereas \ourmethod produces clearer inter-class separation and more compact intra-class distributions across different class groups. Specifically, tail classes such as ``bench'' and unseen classes such as ``wardrobe'' exhibit clearer feature separation from other categories than in the baseline model. This demonstrates the effectiveness of the proposed frequency, scale, and geometry calibration in shaping a more discriminative open-vocabulary semantic space.

\subsection{Evaluations of \ourmethod with Depth Maps Generated by Multiple Models}
\label{sec:mutiple_depth_maps}

\begin{table}[!t]
    \centering
    \settablefont
    \caption{Evaluations of \ourmethod with depth maps generated by multiple models.}
    \label{tab:Depth_Generation_Methods}
    \setlength{\tabcolsep}{22.4pt}
    \begin{tabular}{c|cc}
        \toprule
        \rowcolor[HTML]{F2F2F2}
        Depth Source & Variant & PAS-20 \\
        \hline\hline

        No depth & -- & 94.62 \\
        \hline

        SQLdepth \cite{wang2024sqldepth}
            & -- & 95.16 \\
        Mono-ViFI \cite{liu2024mono}
            & -- & 94.93 \\
        Depth Pro \cite{bochkovskiy2025depth}
            & -- & 94.86 \\
        SC-DepthV3 \cite{sun2023sc}
            & -- & 94.61 \\
        \hline

        & Small & 95.66 \\
        & Base & 95.69 \\
        \multirow{-3}{*}{Depth Anything V2 \cite{yang2024depth}}
            & Large & \textbf{95.89} \\
        \bottomrule
    \end{tabular}
\end{table}

To ensure the reliability of geometric cues, we evaluate \ourmethod with depth maps generated by multiple depth generation models. As shown in Table \ref{tab:Depth_Generation_Methods}, incorporating geometric information consistently improves performance compared with the no-depth setting when using Depth Anything V2 \cite{yang2024depth}. Specifically, its large variant achieves the best performance on the PAS-20 \cite{everingham2010pascal} dataset. Moreover, segmentation performance gradually improves as the capacity of the depth generation model increases, suggesting that stronger variants provide more reliable geometric information.

Moreover, other depth generation models also yield modest gains on the PAS-20 dataset. Notably, SC-DepthV3 \cite{sun2023sc} yields 94.61\% in mIoU, which is slightly below the no-depth baseline. We attribute this outcome to differences in the quality of the generated depth maps. Specifically, inaccurate depth boundaries and scale ambiguity may introduce noisy geometric information, which can interfere with vision-language alignment. These results demonstrate that a high-quality depth generation model is crucial for effectively leveraging geometric information in \ourmethod.

\subsection{Evaluations of \ourmethod under Depth Perturbations}
\label{sec:depth_perturbations}
\begin{table}[!t]
    \centering
    \settablefont
    \caption{Evaluations of \ourmethod with different depth perturbations on the A-150 \cite{zhou2019semantic} dataset under the large configuration. Gaussian noise is applied to the aligned depth maps with different standard deviations, while shuffled depth disrupts the alignment between RGB images and depth maps.}
    \label{tab:depth_perturbations}
    \setlength{\tabcolsep}{32.5pt}
    \begin{tabular}{c|c}
        \toprule
        \rowcolor[HTML]{F2F2F2}
        Depth Condition & A-150 \\
        \hline\hline

        No Depth
            & 36.10 \\
        \hline

        Mild Gaussian noise ($\sigma=0.05$)
            & 35.22 \\
        Strong Gaussian noise ($\sigma=0.15$)
            & 34.29 \\
        Shuffled depth
            & 33.06 \\
        \hline

        \rowcolor[HTML]{E1FCF8}
        Valid aligned depth
            & \textbf{37.71} \\
        \bottomrule
    \end{tabular}
\end{table}

To further investigate whether the performance of \ourmethod depends on the reliability of the input depth maps, we evaluate \ourmethod under different depth perturbations while keeping all other experimental settings unchanged. As shown in Table \ref{tab:depth_perturbations}, \ourmethod achieves the best performance when valid aligned depth maps are utilized. Introducing mild Gaussian noise leads to a performance drop of 2.49\% in mIoU, and the degradation becomes more pronounced under stronger Gaussian noise. Furthermore, replacing the aligned depth maps with shuffled depth maps results in the worst performance. These results indicate that the effectiveness of \ourmethod relies on depth maps that remain spatially aligned with the RGB image and preserve reliable geometric cues. When the spatial alignment is disrupted, depth maps fail to provide reliable geometric cues, leading to inferior segmentation performance.

\subsection{Additional Comparisons of Model Architectures and Inference Efficiency}
\label{sec:model_structure_efficiency_comparison}

\begin{table}[!t]
    \centering
    \settablefont
    \caption{Performance and computational cost comparison between
    CAT-Seg \cite{cho2024cat} and our proposed \ourmethod under the
    base and large configurations. All inference costs exclude the one-time offline depth map generation process.}
    \label{tab:catseg_complexity}
    \setlength{\tabcolsep}{9.2pt}
    \begin{tabular}{c|ccc|cc}
        \toprule
        \rowcolor[HTML]{F2F2F2}
        & \multicolumn{3}{c|}{mIoU (\%) $\uparrow$}
        & & \\
        \cline{2-4}
        \rowcolor[HTML]{F2F2F2}
        \multirow{-2}{*}{Method}
        & A-847
        & A-150
        & PAS-21
        & \multirow{-2}{*}{\shortstack{FLOPs (G)\\$\downarrow$}}
        & \multirow{-2}{*}{\shortstack{FPS\\$\uparrow$}} \\
        \hline

        \multicolumn{6}{c}{Base Configuration} \\
        \hline

        CAT-Seg
        & 12.0 & 31.8 & 77.3 & 1073.4 & 9.3 \\

        \rowcolor[HTML]{E1FCF8}
        \ourmethod
        & \textbf{14.4}
        & \textbf{35.8}
        & \textbf{82.4}
        & \textbf{390.1}
        & \textbf{12.1} \\
        \hline

        \multicolumn{6}{c}{Large Configuration} \\
        \hline

        CAT-Seg
        & \textbf{16.0}
        & \textbf{37.9}
        & 82.5
        & 1976.5
        & 8.4 \\

        \rowcolor[HTML]{E1FCF8}
        \ourmethod
        & 15.8
        & 37.7
        & \textbf{84.1}
        & \textbf{919.9}
        & \textbf{9.4} \\
        \bottomrule
    \end{tabular}
\end{table}

\begin{table}[!t]
    \centering
    \settablefont
    \caption{Plug-and-play evaluation of FATS and SATS integrated
    into CAT-Seg on the A-150 \cite{zhou2019semantic} and PAS-20
    \cite{everingham2010pascal} datasets under the base
    configuration.}
    \label{tab:fats_sats_ablation}
    \setlength{\tabcolsep}{12.8pt}
    \begin{tabular}{c|cc|cc}
        \toprule
        \rowcolor[HTML]{F2F2F2}
        Method & FATS & SATS & A-150 & PAS-20 \\
        \hline\hline

        CAT-Seg
        & $\times$
        & $\times$
        & 31.8
        & 94.6 \\

        + FATS
        & $\checkmark$
        & $\times$
        & 33.0
        & 95.1 \\

        + SATS
        & $\times$
        & $\checkmark$
        & 33.1
        & 95.3 \\

        \rowcolor[HTML]{E1FCF8}
        + FATS + SATS
        & $\checkmark$
        & $\checkmark$
        & \textbf{34.9}
        & \textbf{95.4} \\
        \bottomrule
    \end{tabular}
\end{table}

Existing OVS models adopt different architectures to fulfill their respective objectives. For example, MAFT-Plus \cite{jiao2024collaborative} employs a mask generator to produce class-agnostic mask proposals and collaboratively optimizes the vision and text representations through the representation compensation module and content-dependent transfer module. In contrast, other methods formulate the OVS task as a dense vision-language matching problem and directly refine pixel-level image-text correlations without using an additional mask generator, such as CAT-Seg \cite{cho2024cat}. To examine how these architectural differences affect segmentation performance and computational efficiency, we compare \ourmethod with CAT-Seg under both the base and large configurations. 

As shown in Table \ref{tab:catseg_complexity}, \ourmethod achieves better performance with substantially lower computational cost. Under the base configuration, \ourmethod consistently outperforms CAT-Seg on all datasets while requiring only 36.3\% of its FLOPs. Under the large configuration, \ourmethod remains competitive on the A-150 \cite{zhou2019semantic} dataset and performs better on the PAS-21 \cite{everingham2010pascal} dataset, while requiring only 46.5\% of the FLOPs of CAT-Seg. We attribute this difference to CAT-Seg's aggregation and refinement of dense image-text cost volumes, which require extensive computation over dense CLIP representations. Although CAT-Seg provides a strong cost-aggregation architecture, we select MAFT-Plus as our baseline because its hierarchical proposal-generation and classification pipeline provides explicit stages for calibrating frequency, scale, and geometric information, which is consistent with the objective of \ourmethod.

To further examine the effectiveness of FATS and SATS on a different model architecture, we integrate them into CAT-Seg. As shown in Table \ref{tab:fats_sats_ablation}, FATS and SATS individually improve CAT-Seg from 31.8\% to 33.0\% and 33.1\% in mIoU, respectively, while their combination further improves the performance to 34.9\% in mIoU. These consistent improvements demonstrate the plug-and-play characteristics of FATS and SATS, which can be easily incorporated into different OVS pipelines without modifying their core architectures.

\begin{figure*}[t]
    \centering
    \includegraphics[width=0.99\textwidth]{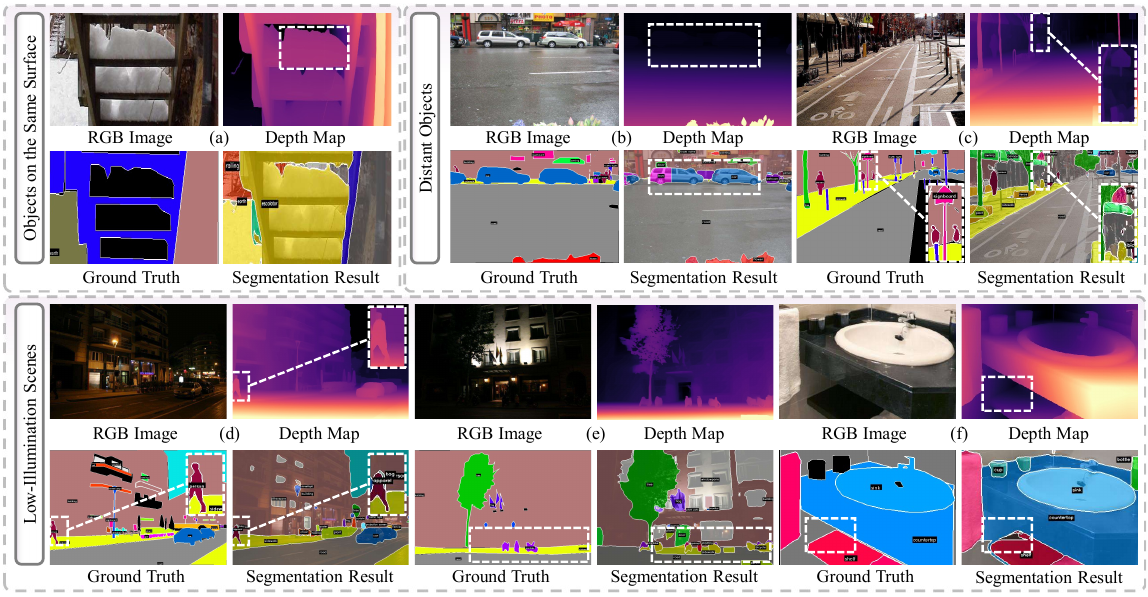}
    \caption{Failure cases with degraded depth quality. Objects on the same surface, distant objects, and low-illumination scenes may lead to inaccurate depth estimation, weakening the geometric priors used by BAAC and resulting in ambiguous object boundaries and inaccurate segmentation. Challenging areas are highlighted with white dashed boxes.}
    \label{fig:bad_depth}
\end{figure*}
\subsection{Failure Cases with Degraded Depth Quality}
\label{sec:degraded_depth_failure_cases}

While \ourmethod exhibits significant progress, it still faces challenges in several scenarios where the generated depth maps fail to provide reliable structural grounding. As illustrated in Fig. \ref{fig:bad_depth}, we identify three representative cases involving objects on the same surface, distant objects with inaccurate depth boundaries, and low-illumination scenes. For objects located on the same surface in Fig. \ref{fig:bad_depth}(a), the depth map provides similar responses for the snow and the stairway, making it difficult to infer object-level independence and causing them to be merged in the segmentation result. Moreover, in Fig. \ref{fig:bad_depth}(c), the depth map preserves the distant traffic sign but fails to capture its supporting pole. This discontinuous geometric structure weakens the structural grounding of the complete object and leads to incomplete segmentation. A similar correspondence between degraded depth maps and segmentation results is also observed in low-illumination scenes. The incomplete depth structure of the pedestrian in Fig. \ref{fig:bad_depth}(d) leads to a partial segmentation mask. Similarly, the blurred depth boundary of the shelf in Fig. \ref{fig:bad_depth}(f) causes it to blend with the background and leads to an incorrect segmentation result. These failure cases show that degraded geometric cues can propagate through the boundary-aware attention bias and interfere with fine-grained boundary perception, causing the predicted masks to deviate from the ground truth. Therefore, future work will investigate adaptive calibration strategies that dynamically adjust the contribution of geometric cues according to the quality of the generated depth maps, thereby improving robustness while preserving semantic alignment and zero-shot generalization.

\section{Conclusion and Future Work}
\label{sec:conclusion}

In this study, we addressed the degradation of open-vocabulary segmentation performance on tail and unseen classes by proposing \ourmethod, a framework that establishes a strong baseline through frequency, scale, and geometry calibration. Extensive experiments across multiple benchmarks demonstrate that our method improves the recognition of long-tail, unseen, and small-scale classes while preserving zero-shot generalization. Further analyses of class frequency, object scale, depth quality, input resolution, and different model architectures provide additional evidence for the effectiveness and applicability of \ourmethod. Detailed analyses, including class-wise evaluations, per-category pixel statistics, input-resolution analysis, additional qualitative comparisons, and further ablation studies, are provided in the supplementary material, which offers additional support for the effectiveness and applicability of \ourmethod.
Future work will focus on improving fine-grained discrimination among semantically similar categories and developing more adaptive calibration strategies for diverse long-tailed and open-world scenarios. 

{
    \small
    \bibliographystyle{IEEEtran}
    \bibliography{main}
}

\setlength{\parindent}{0pt}
\footnotesize
\vspace{5pt}

\clearpage
\endgroup

\etocdepthtag{appendixmatter}
\setcounter{section}{0}
\setcounter{figure}{0}
\setcounter{table}{0}
\setcounter{equation}{0}
\ifdefined\theHsection\renewcommand{\theHsection}{supp.\arabic{section}}\fi
\ifdefined\theHfigure\renewcommand{\theHfigure}{supp.\arabic{figure}}\fi
\ifdefined\theHtable\renewcommand{\theHtable}{supp.\arabic{table}}\fi
\ifdefined\theHequation\renewcommand{\theHequation}{supp.\arabic{equation}}\fi
\renewcommand{\ourmethod}{{\fontfamily{lmtt}\selectfont \textbf{TailorSeg}}\xspace}
\normalem
\title{TailorSeg: Frequency, Scale, and \\ Geometry Calibration for Open-Vocabulary Segmentation\\
 -Supplementary Material-}

\author{
Sicen Guo$^{\orcidicon{0009-0000-8079-8056}\,}$,
Kuan-Hsun Chen$^{\orcidicon{0009-0000-0888-7580}\,}$,
Ruiheng Wang$^{\orcidicon{0009-0003-3711-4458}\,}$,
Jiahang Li$^{\orcidicon{0009-0005-8379-249X}\,}$,
Yukki Hong$^{\orcidicon{0009-0001-0800-4343}\,}$,
Xiaoyu Tang$^{\orcidicon{0000-0002-6038-9623}\,}$,\\
Wei Ye$^{\orcidicon{0000-0002-3784-7788}\,}$,
Hanli Wang$^{\orcidicon{0000-0002-9999-4871}\,}$,~\IEEEmembership{Senior Member,~IEEE},
Rui Fan$^{\orcidicon{0000-0003-2593-6596}\,}$,~\IEEEmembership{{Senior} Member,~IEEE}
}

\normalem
\maketitle

\begingroup
\definecolor{toclightblue}{RGB}{66, 133, 244} 
\hypersetup{linkcolor=toclightblue}
\setcounter{tocdepth}{2}
\footnotesize
\setlength{\parskip}{0pt}
\etocsettagdepth{mainmatter}{none}
\etocsettagdepth{appendixmatter}{subsection}
\tableofcontents
\endgroup

In this supplementary material, we provide further methodological details and experimental evidence to complement the main text. We first introduce benchmark datasets, and network architecture of \ourmethod, followed by implementation details regarding training strategies and data augmentation. We then investigate the efficiency of offline depth map generation and analyze the computational complexity and inference efficiency of individual modules. Additional experiments examine the effects of different VFM initializations and input resolutions, disentangle the contributions of geometric cues and DINOv2 features, and investigate the relative contributions of the in-vocabulary and out-of-vocabulary classifiers. Furthermore, we extend the comparisons with state-of-the-art OVS methods and analyze class-wise frequencies, predicted temperatures, segmentation performance, and pixel-level class imbalance. To assess the robustness of \ourmethod, we investigate its sensitivity to the boundary-aware bias scaling factor and training batch size, and evaluate the consistency of component-wise improvements across three independent runs. We also present additional qualitative comparisons of prediction probabilities and segmentation results to illustrate the effects of frequency, scale, and geometry calibration on tail, small-scale, and unseen categories. Failure cases associated with annotation granularity and semantic ambiguity are further discussed. Finally, we clarify the relationship between empirical class frequencies and MLP-predicted temperatures, distinguish crop size from input image resolution, and discuss broader applications and future research directions.

\section{Datasets Information}
\label{sec:appendix_Data}

To comprehensively evaluate the effectiveness and generalizability of our proposed \ourmethod in the OVS task, we perform extensive experiments on four widely adopted benchmarks: COCO-Stuff 164K \cite{caesar2018coco}, ADE20K \cite{zhou2019semantic}, Pascal-Context \cite{mottaghi2014role}, and Pascal-VOC \cite{everingham2010pascal}.

\textbf{COCO-Stuff 164K.} COCO-Stuff is a core benchmark for large-scale scene parsing. It contains 164K highly complex images with dense pixel-level annotations covering 171 semantic classes. We use 118K images from the training split to train \ourmethod and evaluate performance on validation splits of three other benchmarks.

\textbf{ADE20K.} ADE20K consists of 20K training images and 2K validation images covering a diverse range of indoor and outdoor scenes with complex spatial layouts and rich semantic annotations. We evaluate \ourmethod and SoTA methods on two variants of this dataset, A-847 and A-150, which contain 847 and 150 classes, respectively.

\textbf{Pascal-Context.} Pascal-Context serves as a challenging dataset providing rich contextual information for natural environments. For zero-shot evaluation, it is divided into the PC-59 and the PC-459 benchmarks of varying complexity. PC-59 features 59 high-frequency classes, while PC-459 consists of 459 classes. 

\textbf{Pascal-VOC.} Pascal-VOC contains 20 foreground object classes and 1 background class. We use its validation split of 1449 images to evaluate all methods excluding the background class, forming the PAS-20 benchmark. Furthermore, we assign the background class to pixels predicted as PC-59 categories that are not in PAS-20 following \cite{ghiasi2022scaling}, which leads to the PAS-21 benchmark.

\section{Network Architecture}
\label{sec:network_architecture} 

We further describe four main components of our network architecture: VLMs and VFMs, the mask generator, the in-vocabulary classifier, and the out-of-vocabulary classifier.

\textbf{VLMs and VFMs.}
We utilize ConvNeXt-B and ConvNeXt-L \cite{radford2021learning} as our vision-language models (VLMs) and employ DINOv2 ViT-B/16 and ViT-L/14 \cite{oquab2023dinov2} as our vision foundation models (VFMs) for base and large configurations, respectively.
Specifically, a frozen CLIP text encoder (CLIP-T) is utilized to generate text embeddings for subsequent classification. Meanwhile, a CLIP vision encoder (CLIP-V) produces a geometric-context feature pyramid $\mathcal{F}^G$. In addition, the visual features produced by the VFM are integrated with the heterogeneous feature pyramid in the boundary-aware attention constraint (BAAC) module to enhance boundary perception while preserving vision-language alignment.

\textbf{Mask Generator.}
We follow Mask2Former \cite{cheng2022masked} to construct our class-agnostic mask generator, utilizing a multi-scale pixel decoder and a transformer decoder equipped with 100 learnable mask queries. Specifically, the heterogeneous feature pyramid $\mathcal{F}^{H}$ from our BAAC module is fed into the transformer decoder. Each layer of the decoder sequentially refines the mask queries by passing them through a masked-attention module, a self-attention mechanism, and a feed-forward network (FFN). By facilitating the interaction between masked queries and local geometric cues, this architecture effectively preserves the semantically aligned context features while enhancing fine-grained boundary perception. To ensure precise supervision during training, we employ the Hungarian matching algorithm \cite{kuhn1955hungarian} to establish an optimal one-to-one correspondence between the generated mask proposals and ground-truth annotations, thereby enhancing the segmentation performance on novel classes.

\textbf{In-Vocabulary Classifier.}
The in-vocabulary classifier produces classification logits from mask queries and text embeddings, which are then calibrated by the frequency-aware temperature scaler (FATS) and scale-aware temperature scaler (SATS) modules. The FATS module performs frequency-aware calibration on the logit scale according to class-wise frequency, thereby suppressing the excessive confidence of head classes and boosting responses of tail classes. Meanwhile, the SATS module adaptively calibrates the classification confidence based on the scale of the target class, mitigating the issue where small-scale objects are often neglected and blended into the background due to weak activation responses. In this work, calibration does not refer to probabilistic calibration of confidence estimates. Therefore, the analyses in this work mainly focus on class-frequency statistics and temperature values rather than ECE or reliability-based metrics.

\textbf{Out-of-Vocabulary Classifier.}
Since the model is trained on a limited number of classes, relying solely on an in-vocabulary classifier inevitably limits its generalization ability to rare and novel classes. To overcome this, we incorporate an out-of-vocabulary classifier that leverages the inherent zero-shot generalization capabilities of CLIP to identify unseen or rare classes. Specifically, this out-of-vocabulary branch performs mask pooling on the CLIP visual features, which are then matched with the text embeddings via matrix multiplication to produce the out-of-vocabulary logits. 
This classifier effectively maintains CLIP's native zero-shot generalization ability, enabling the framework to recognize rare or unseen classes in diverse real-world scenarios.

\begin{table*}[!t]
    \centering
    \settablefont
    \setlength{\tabcolsep}{32pt}
    \renewcommand{\arraystretch}{1.05}
    \caption{Efficiency of offline depth map generation pipeline on the A-150 \cite{zhou2019semantic} dataset. The depth map is generated with a batch size of one and 20 warm-up iterations.}
    \label{tab:offline_depth_efficiency}

    \begin{tabular}{c|c|c|c}
        \toprule[1pt]
        \rowcolor[HTML]{F2F2F2}
        \multicolumn{4}{c}{\textbf{Per-image Latency}} \\
        \hline
        Processing Stage & Time (ms)
            & Processing Stage & Time (ms) \\
        \hline
        Image decoding
            & 1.42
            & Resizing/normalization
            & 0.49 \\
        Input preprocessing
            & 15.11
            & PNG encoding/writing
            & 9.08 \\
        CPU-to-GPU transfer
            & 0.73
            & Framework/control flow
            & 0.31 \\
        Depth generation
            & 47.45
            & \cellcolor[HTML]{E1FCF8}\textbf{End-to-end generation}
            & \cellcolor[HTML]{E1FCF8}\textbf{74.58} \\
        \hline\hline
        \rowcolor[HTML]{F2F2F2}
        \multicolumn{4}{c}{\textbf{Overall Generation Efficiency}} \\
        \hline
        Efficiency Metric & Value
            & Efficiency Metric & Value \\
        \hline
        Generation time per image (ms)
            & 74.58
            & Peak allocated GPU memory (GB)
            & 1.87 \\
        GPU inference FPS (images/s)
            & 21.08
            & Peak reserved GPU memory (GB)
            & 2.43 \\
        End-to-end FPS (images/s)
            & 13.38
            & \multicolumn{2}{c}{} \\
        \bottomrule[1pt]
    \end{tabular}
\end{table*}

\begin{table*}[!t]
    \centering
    \settablefont
    \setlength{\tabcolsep}{14.4pt}
    \renewcommand{\arraystretch}{1.08}
    \caption{Module-wise complexity and inference efficiency under the base and large configurations of our proposed \ourmethod. All measurements are obtained using a crop size of $384\times384$ and a batch size of one on the A-150 \cite{zhou2019semantic} dataset. Content-Dependent Transfer is the original module in MAFT-Plus \cite{jiao2024collaborative}.}
    \label{tab:computational_efficiency}

    \begin{tabular}{c|ccc|ccc}
        \toprule[1pt]
        \rowcolor[HTML]{F2F2F2}
        \multicolumn{7}{c}{\textbf{Module-wise Complexity}} \\
        \hline
            & \multicolumn{3}{c|}{Base Configuration}
            & \multicolumn{3}{c}{Large Configuration} \\
        \cline{2-7}
        \multirow{-2}{*}{Module}
            & Params (M)
            & Trainable (M)
            & FLOPs (G)
            & Params (M)
            & Trainable (M)
            & FLOPs (G) \\
        \hline
        CLIP-V
            & 88.22 & 88.22 & 90.85
            & 199.78 & 199.78 & 204.11 \\
        CLIP-T
            & 91.16 & 0.00 & 0.00
            & 152.00 & 0.00 & 0.00 \\
        Mask Generator
            & 20.30 & 20.30 & 53.86
            & 20.56 & 20.56 & 55.36 \\
        In-Vocabulary Classifier
            & 0.36 & 0.36 & 5.96
            & 0.40 & 0.40 & 6.13 \\
        Out-of-Vocabulary Classifier
            & & & & & & \\
        \quad - Content-Dependent Transfer
            & 2.05 & 2.05 & 1.38
            & 2.96 & 2.96 & 1.95 \\
        \hline
        Depth CLIP-V
            & 88.22 & 88.22 & 90.85
            & 199.78 & 199.78 & 204.11 \\
        BAAC.VFM
            & 85.94 & 0.00 & 111.07
            & 303.88 & 0.00 & 382.41 \\
        BAAC.Interactor
            & 27.39 & 27.39 & 36.12
            & 51.76 & 51.76 & 65.72 \\
        FATS
            & 0.10 & 0.10 & 0.04
            & 0.12 & 0.12 & 0.05 \\
        SATS
            & 0.00 & 0.00 & 0.01
            & 0.00 & 0.00 & 0.01 \\
        \hline
        \rowcolor[HTML]{E1FCF8}
        \textbf{Total}
            & \textbf{403.74}
            & \textbf{226.64}
            & \textbf{390.14}
            & \textbf{931.24}
            & \textbf{475.36}
            & \textbf{919.85} \\
        \hline\hline
        \rowcolor[HTML]{F2F2F2}
        \multicolumn{7}{c}{\textbf{Inference Efficiency}} \\
        \hline
        Metric
            & \multicolumn{3}{c|}{Base Configuration}
            & \multicolumn{3}{c}{Large Configuration} \\
        \hline
        Latency (ms/image)
            & \multicolumn{3}{c|}{82.85}
            & \multicolumn{3}{c}{106.16} \\
        FPS
            & \multicolumn{3}{c|}{12.07}
            & \multicolumn{3}{c}{9.42} \\
        Peak Allocated Memory (GB)
            & \multicolumn{3}{c|}{3.05}
            & \multicolumn{3}{c}{5.73} \\
        Peak Reserved Memory (GB)
            & \multicolumn{3}{c|}{3.47}
            & \multicolumn{3}{c}{6.43} \\
        \bottomrule[1pt]
    \end{tabular}
\end{table*}

\section{Additional Experimental Results}
\label{sec:additional_experiments}
\subsection{Implementation Details}
\label{sec:appendix_ID}

We provide comprehensive implementation details of our proposed \ourmethod, including training strategy and data augmentation, which complement the discussions in Sect. IV-A of the main text.

\textbf{Training Strategy.} We utilize the AdamW optimizer \cite{loshchilov2017decoupled} with a polynomial learning rate decay strategy throughout our training process. The momentum and weight decay parameters are set to 0.9 and $2\times{10}^{-5}$, respectively. The initial base learning rate is set to $1\times{10}^{-4}$. To facilitate stable fine-tuning of the pretrained backbones, we additionally apply a learning rate multiplier of 0.1 to their trainable parameters. All trainable parameters follow the same polynomial decay schedule with a power of 0.9.

\textbf{Data Augmentation.} During training, each input image is first resized so that its shorter side is 384 pixels, followed by a crop to a fixed spatial resolution of 384 $\times$ 384. We also apply color jittering with a probability of 0.5, which increases the diversity of input images by changing the color channels of the image. In addition, horizontal flipping, which changes images symmetrically from left to right, is employed to enhance \ourmethod's generalization ability in diverse scenarios. Collectively, these augmentation strategies can improve \ourmethod's robustness to variations in scale, appearance, and spatial layout.

\subsection{Details of Offline Depth Map Generation Pipeline and Efficiency}
\label{sec:offline_depth_generation}

To obtain high-quality geometric cues, we use a frozen DINOv2 ViT-B/16 \cite{oquab2023dinov2} model with the official pretrained heads to generate dense depth maps. Specifically, the frozen DINOv2 encoder and the DPT decoder \cite{ranftl2021vision} predict a depth map for each RGB image. Each prediction is then resized to match the resolution of the corresponding RGB image and stored as a geometric input to our proposed \ourmethod. All of the depth maps are generated in advance before training and testing.
To further demonstrate its high efficiency, we provide a detailed efficiency analysis of the offline depth generation pipeline. As shown in Table \ref{tab:offline_depth_efficiency}, the pipeline requires an average of 74.58 ms to generate a depth map, leading to an end-to-end FPS of 13.38 images/s. The depth generation stage costs the most time, accounting for 47.45 ms per image and reaching a GPU inference FPS of 21.08 images/s. These results indicate that depth maps can be generated efficiently with limited memory consumption through the DINOv2 encoder and the DPT decoder.

\subsection{Analysis of Module-wise Complexity and Inference Efficiency}
\label{sec:computational_efficiency}

As shown in Table \ref{tab:computational_efficiency}, we analyze the computational efficiency of \ourmethod in terms of the numbers of total and trainable parameters, FLOPs, inference latency, FPS, and memory consumption. The first five rows correspond to the original modules of the baseline model, while those below are additional modules introduced by \ourmethod. Most of the additional computational cost comes from the depth CLIP-V and the BAAC module due to the VFM and the Interactor. For deployment in resource-constrained environments, this computational cost can be reduced by using a lower input resolution and selecting a smaller VFM for BAAC, as discussed in Sect. \ref{sec:vfm_input_resolution}. In contrast, FATS and SATS are lightweight, with SATS introducing no additional parameters and requiring only 0.01 GFLOPs. These results demonstrate that \ourmethod achieves superior performance while maintaining a favorable balance between model capacity and computational efficiency during both training and inference.

\subsection{Evaluations of \ourmethod under Different VFMs and Input Resolutions}
\label{sec:vfm_input_resolution}

\begin{table}[!t]
    \centering
    \settablefont
    \caption{Comparisons of a different VFM under the base and large configurations on the A-150 \cite{zhou2019semantic} and PAS-20 \cite{everingham2010pascal} datasets. We vary only the VFM while keeping other settings unchanged.}
    \label{tab:vfm_comparison}
    \setlength{\tabcolsep}{16.2pt}
    \renewcommand{\arraystretch}{1.10}

    \begin{tabular}{c|cc|cc}
        \toprule
        \rowcolor[HTML]{F2F2F2}
            & \multicolumn{2}{c|}{A-150}
            & \multicolumn{2}{c}{PAS-20} \\
        \cline{2-5}
        \rowcolor[HTML]{F2F2F2}
        \multirow{-2}{*}{VFM}
            & Base & Large & Base & Large \\
        \hline\hline
        \rowcolor[HTML]{E1FCF8}
        DINOv2
            & \textbf{35.8}
            & \textbf{37.7}
            & \textbf{95.6}
            & \textbf{95.9} \\
        BEiTv2
            & 35.5
            & \textbf{37.7}
            & 95.5
            & 95.8 \\
        \bottomrule
    \end{tabular}
\end{table}

\begin{table}[!t]
    \centering
    \settablefont
    \caption{Evaluations of \ourmethod under different input resolutions on the A-150 \cite{zhou2019semantic} dataset. We use DINOv2 \cite{oquab2023dinov2} as our VFM during evaluations and vary only the resolution of the resized image while keeping other settings unchanged.}
    \label{tab:input_resolution_ablation}
    \setlength{\tabcolsep}{8.9pt}
    \renewcommand{\arraystretch}{1.10}

    \begin{tabular}{c|c|ccc}
        \toprule
        \rowcolor[HTML]{F2F2F2}
            & Input
            & mIoU (\%)
            & FPS
            & Peak Memory \\
        \rowcolor[HTML]{F2F2F2}
        \multirow{-2}{*}{Configuration}
            & Resolution
            & $\uparrow$
            & $\uparrow$
            & (GB) $\downarrow$ \\
        \hline\hline
        \multirow{4}{*}{Base}
            & $320\!\times\!320$ & 34.47 & 11.39 & 3.39 \\
            & $384\!\times\!384$ & 34.57 & 11.23 & 3.39 \\
            & $512\!\times\!512$ & 35.51 & 7.90  & 4.89 \\
            & $640\!\times\!640$
            & \textbf{35.89}
            & 5.35
            & 4.92 \\
        \hline
        \multirow{4}{*}{Large}
            & $320\!\times\!320$ & 34.50 & 9.76 & 6.29 \\
            & $384\!\times\!384$ & 34.88 & 9.70 & 6.29 \\
            & $512\!\times\!512$ & 36.17 & 5.38 & 7.85 \\
            & $640\!\times\!640$
            & \textbf{36.84}
            & 5.21
            & 7.86 \\
        \bottomrule
    \end{tabular}
\end{table}

To demonstrate the robustness of \ourmethod, we further evaluate \ourmethod using BEiTv2 \cite{peng2022beit} as our VFM. As presented in Table \ref{tab:vfm_comparison}, \ourmethod consistently improves performance across different VFM pre-trained weights, indicating that its performance gains are not tied to a specific VFM initialization. Subsequently, we investigate the effect of input image resolutions using DINOv2 \cite{oquab2023dinov2} while keeping all other settings unchanged. As shown in Table \ref{tab:input_resolution_ablation}, both configurations achieve the best performance at a resolution of $640\times640$. This result suggests that the performance gains are consistent across different resolutions. However, increasing the input resolution also reduces inference speed and increases memory consumption, which highlights the balance between segmentation performance and inference efficiency. Overall, these results, together with those obtained using different VFMs, demonstrate that the performance gains of \ourmethod are not specific to a particular VFM or input resolution.

\subsection{Analysis of Performance Gains from Geometric Cues and DINOv2 Features}
\label{sec:geometric_cues_dinov2}

\begin{table}[!t]
    \centering
    \settablefont
    \caption{Analysis of performance gains from DINOv2 features and geometric cues on the A-150 \cite{zhou2019semantic} dataset. All variants are trained for 20K iterations.}
    \label{tab:depth_cue_capacity_ablation}
    \setlength{\tabcolsep}{8.6pt}
    \renewcommand{\arraystretch}{1.10}

    \begin{tabular}{c|ccc|c}
        \toprule
        \rowcolor[HTML]{F2F2F2}
        Variation
            & \makecell{DINOv2\\Features}
            & \makecell{Boundary\\Prior}
            & \makecell{Distance\\Prior}
            & A-150 \\
        \hline\hline
        Baseline
            & & & & 31.6 \\
        + DINOv2
            & $\checkmark$
            & &
            & 32.0 \\
        \rowcolor[HTML]{E1FCF8}
        + Geometric Cues
            & $\checkmark$
            & $\checkmark$
            & $\checkmark$
            & \textbf{32.7} \\
        \hline
        \quad w/o Boundary Prior
            & $\checkmark$
            &
            & $\checkmark$
            & 32.2 \\
        \quad w/o Distance Prior
            & $\checkmark$
            & $\checkmark$
            &
            & 32.2 \\
        \bottomrule
    \end{tabular}
\end{table}

We further analyze whether the performance gains of \ourmethod mainly stem from the features extracted from DINOv2 \cite{oquab2023dinov2} or the introduced geometric cues, as shown in Table IV on page 7 of the main text. As presented in Table \ref{tab:depth_cue_capacity_ablation}, we also provide a detailed version. Adding DINOv2 features improves the baseline performance by 0.4\% in mIoU, indicating that the stronger feature representation of DINOv2 provides a solid foundation for open-vocabulary segmentation. Subsequently, adding each prior individually yields an additional 0.2\% improvement, and further equipping the model with all priors achieves the best performance of 32.7\% in mIoU. These results suggest that while DINOv2 features contribute to the performance improvement, substantial gains mainly come from the introduced geometric cues and geometry calibration.

\subsection{Contributions of In-Vocabulary and Out-of-Vocabulary Classifiers}
\label{sec:Ensemble_Methods}

\begin{table}[!t]
    \centering
    \settablefont
    \caption{Different contribution settings for the in-vocabulary and out-of-vocabulary classifiers under the large configuration across various benchmarks. The highlighted row denotes our final setting.}
    \label{tab:ensemble_settings}
    \setlength{\tabcolsep}{6.4pt}
    \renewcommand{\arraystretch}{1.10}

    \begin{tabular}{cc|ccccc}
        \toprule
        \rowcolor[HTML]{F2F2F2}
        \multicolumn{2}{c|}{Contribution Settings}
            & \multicolumn{5}{c}{Zero-Shot Evaluation} \\
        \rowcolor[HTML]{F2F2F2}
        Out-vocab. & In-vocab.
            & A-847 & PC-459 & A-150 & PC-59 & PAS-20 \\
        \hline\hline
        0.9 & 0.1
            & 15.7 & 20.8 & 36.2 & 59.5 & \textbf{96.4} \\
        \rowcolor[HTML]{E1FCF8}
        \textbf{0.8} & \textbf{0.2}
            & \textbf{15.8} & 21.9 & \textbf{37.7}
            & \textbf{60.2} & 95.9 \\
        0.7 & 0.3
            & 15.2 & \textbf{22.2} & 36.8
            & \textbf{60.2} & 96.0 \\
        0.6 & 0.4
            & 14.7 & 21.5 & 35.5
            & \textbf{60.2} & 96.1 \\
        0.5 & 0.5
            & 14.1 & 20.1 & 34.1
            & \textbf{60.2} & 95.9 \\
        \bottomrule
    \end{tabular}
\end{table}

\begin{table*}[!t]
    \centering
    \settablefont
    \caption{
            Comprehensive comparisons with state-of-the-art methods across
            multiple benchmarks. * indicates that we retrain the model according
            to the official code for fair comparisons. $\dagger$ denotes the
            retrained version of the model on the full COCO-Stuff
            \cite{caesar2018coco} dataset. ``LN'' denotes the Localized Narratives
             \cite{pont2020connecting} dataset.
        }
    \label{tab:full_sota}
    \setlength{\tabcolsep}{7.7pt}
    \renewcommand{\arraystretch}{1.08}
    \begin{tabular}{l|c|c|c|cccccc}
        \toprule[1pt]
        \rowcolor[HTML]{F2F2F2}
        Model & VLM & Training Dataset & Additional Dataset
        & A-847 & PC-459 & A-150 & PC-59 & PAS-20 & PAS-21 \\
        \hline\hline
        SPNet {\scriptsize\clgray{[CVPR'19]} \cite{xian2019semantic}} & - & PASCAL VOC & \ding{55} & - & - & - & 24.3 & 18.3 & - \\
        ZS3Net {\scriptsize\clgray{[NeurIPS'19]} \cite{bucher2019zero}} & - & PASCAL VOC & \ding{55} & - & - & - & 19.4 & 38.3 & - \\
        LSeg {\scriptsize\clgray{[ICLR'22]} \cite{li2022language}} & ViT-B & PASCAL VOC-15 & \ding{55} & - & - & - & - & 47.4 & - \\
        LSeg+ {\scriptsize\clgray{[ECCV'22]} \cite{ghiasi2022scaling}} & ALIGN & COCO-Stuff & \ding{55} & 2.5 & 5.2 & 13.0 & 36.0 & - & 59.0 \\
        SimSeg* {\scriptsize\clgray{[ECCV'22]} \cite{xu2022simple}} & ViT-B & COCO-Stuff & \ding{55} & 6.9 & 9.7 & 21.1 & 51.9 & 91.8 & - \\
        GroupViT {\scriptsize\clgray{[CVPR'22]} \cite{xu2022groupvit}} & ViT-S & GCC+YFCC & \ding{55} & 4.3 & 4.9 & 10.6 & 25.9 & 50.7 & - \\
        ZegFormer {\scriptsize\clgray{[CVPR'22]} \cite{ding2022decoupling}} & ViT-B & COCO-Stuff-156 & \ding{55} & 4.9 & 9.1 & 16.9 & 42.8 & 86.2 & 62.7 \\
        ZegFormer$\dagger$ {\scriptsize\clgray{[CVPR'22]} \cite{ding2022decoupling}} & ViT-B & COCO-Stuff & \ding{55} & 5.6 & 10.4 & 18.0 & 45.5 & 89.5 & 65.5 \\
        ZSseg {\scriptsize\clgray{[ECCV'22]} \cite{xu2022simple}} & ViT-B & COCO-Stuff & \ding{55} & 7.0 & - & 20.5 & 47.7 & 88.4 & - \\
        OpenSeg {\scriptsize\clgray{[ECCV'22]} \cite{ghiasi2022scaling}} & ALIGN & COCO Panoptic+LN & \ding{51} & 4.4 & 7.9 & 17.5 & 40.1 & - & 63.8 \\
        OVSeg {\scriptsize\clgray{[CVPR'23]} \cite{liang2023open}} & ViT-B & COCO-Stuff & \ding{51} & 7.1 & 11.0 & 24.8 & 53.3 & 92.6 & - \\
        ZegCLIP {\scriptsize\clgray{[CVPR'23]} \cite{zhou2023zegclip}} & ViT-B & COCO-Stuff-156 & \ding{55} & - & - & - & 41.2 & 93.6 & - \\
        SAN {\scriptsize\clgray{[CVPR'23]} \cite{xu2023side}} & ViT-B & COCO-Stuff & \ding{55} & 10.1 & 12.6 & 27.5 & 53.8 & 94.0 & - \\
        DeOP {\scriptsize\clgray{[ICCV'23]} \cite{han2023open}} & ViT-B & COCO-Stuff-156 & \ding{55} & 7.1 & 9.4 & 22.9 & 48.8 & 91.7 & - \\
        PACL {\scriptsize\clgray{[CVPR'23]} \cite{mukhoti2023open}} & ViT-B & GCC+YFCC & \ding{55} & - & - & 31.4 & 50.1 & 72.3 & - \\
        SED {\scriptsize\clgray{[CVPR'24]} \cite{xie2024sed}} & ViT-B & COCO-Stuff & \ding{55} & 11.4 & 18.6 & 31.6 & 57.3 & 94.4 & - \\
        EBSeg {\scriptsize\clgray{[CVPR'24]} \cite{shan2024open}} & ViT-B & COCO-Stuff & \ding{55} & 11.1 & 17.3 & 30.0 & 56.7 & 94.6 & - \\
        CAT-Seg {\scriptsize\clgray{[CVPR'24]} \cite{cho2024cat}} & ViT-B & COCO-Stuff & \ding{55} & 12.0 & 19.0 & 31.8 & 57.5 & 94.6 & 77.3 \\
        MAFT-Plus {\scriptsize\clgray{[ECCV'24]} \cite{jiao2024collaborative}} & ConvNeXt-B & COCO-Stuff & \ding{55} & 13.2 & 14.2 & 33.6 & 55.9 & 93.9 & - \\
        EOV-Seg (S) {\scriptsize\clgray{[AAAI'25]} \cite{niu2025eov}} & ResNet50 & COCO Panoptic & \ding{55} & 6.6 & 11.5 & 21.9 & 46.0 & 87.2 & - \\
        EOV-Seg (M) {\scriptsize\clgray{[AAAI'25]} \cite{niu2025eov}} & ResNet50x4 & COCO Panoptic & \ding{55} & 7.8 & 12.2 & 25.5 & 51.8 & 91.2 & - \\
        ELSE-Net {\scriptsize\clgray{[AAAI'25]} \cite{zhao2025excluding}} & ViT-B & COCO-Stuff & \ding{55} & 10.3 & - & 27.9 & 54.3 & 95.1 & - \\
        OPMapper {\scriptsize\clgray{[NeurIPS'25]} \cite{wangopmapper}} & ViT-B & COCO-Stuff & \ding{55} & - & - & 31.3 & 56.2 & 94.0 & 74.8 \\
        \rowcolor[HTML]{E1FCF8}
        \ourmethod (ours) & ConvNeXt-B & COCO-Stuff & \ding{55}
        & \textbf{14.4} & \textbf{19.7} & \textbf{35.8}
        & \textbf{59.1} & \textbf{95.6} & \textbf{82.4} \\
        \hline
        LSeg {\scriptsize\clgray{[ICLR'22]} \cite{li2022language}} & ViT-L & PASCAL VOC-15 & \ding{55} & - & - & - & - & 52.3 & - \\
        OpenSeg {\scriptsize\clgray{[ECCV'22]} \cite{ghiasi2022scaling}} & ALIGN & COCO Panoptic+LN & \ding{51} & 8.1 & 11.5 & 26.4 & 44.8 & 70.2 & -  \\
        SimSeg* {\scriptsize\clgray{[ECCV'22]} \cite{xu2022simple}} & ViT-L & COCO-Stuff & \ding{55} & 7.1 & 10.2 & 21.7 & 52.2 & 92.3 & - \\
        OVSeg {\scriptsize\clgray{[CVPR'23]} \cite{liang2023open}} & ViT-L & COCO-Stuff & \ding{51} & 9.0 & 12.4 & 29.6 & 55.7 & 94.5 & - \\
        ODISE {\scriptsize\clgray{[CVPR'23]} \cite{xu2023open}} & ViT-L & COCO-Stuff & \ding{55} & 11.1 & 14.5 & 29.9 & 57.3 & - & - \\
        HIPIE {\scriptsize\clgray{[NeurIPS'23]} \cite{wang2023hierarchical}} & BERT-B & COCO Panoptic & \ding{51} & - & - & 29.0 & 59.3 & - & 83.3 \\
        FC-CLIP {\scriptsize\clgray{[NeurIPS'23]} \cite{yu2023convolutions}} & ConvNeXt-L & COCO Panoptic & \ding{55} & 14.8 & 18.2 & 34.1 & 58.4 & 95.4 & 81.8 \\
        SAN {\scriptsize\clgray{[CVPR'23]} \cite{xu2023side}} & ViT-L & COCO-Stuff & \ding{55} & 12.4 & 15.7 & 32.1 & 57.7 & 94.6 & - \\
        MAFT {\scriptsize\clgray{[NeurIPS'23]} \cite{jiao2023learning}} & ViT-L & COCO-Stuff & \ding{55} & 12.7 & 16.2 & 33.0 & 59.0 & 92.1 & - \\
        MAFT-Plus {\scriptsize\clgray{[ECCV'24]} \cite{jiao2024collaborative}} & ConvNeXt-L & COCO-Stuff & \ding{55} & 15.1 & 21.6 & 36.1 & 59.4 & \textbf{96.5} & - \\
        EOV-Seg (L) {\scriptsize\clgray{[AAAI'25]} \cite{niu2025eov}} & ConvNeXt-L & COCO Panoptic & \ding{55} & 12.8 & 16.8 & 32.1 & 56.9 & 94.8 & - \\
        \rowcolor[HTML]{E1FCF8}
        \ourmethod (ours) & ConvNeXt-L & COCO-Stuff & \ding{55}
        & \textbf{15.8} & \textbf{21.9} & \textbf{37.7}
        & \textbf{60.2} & 95.9 & \textbf{84.1} \\
        \bottomrule[1pt]
    \end{tabular}
\end{table*}
We analyze the relative contributions of the in-vocabulary and out-of-vocabulary classifiers as presented in Table \ref{tab:ensemble_settings}. Specifically, we adopt the arithmetic ensemble method through a linear combination of the predictions from the two classifiers. Assigning a relatively larger contribution to the out-of-vocabulary classifier generally improves performance on the A-847 and A-150 \cite{zhou2019semantic} datasets. In particular, the highlighted setting, which assigns a contribution of 0.8 to the out-of-vocabulary classifier, achieves the best results on the A-847 and A-150 datasets. Moreover, \ourmethod ties for the best performance on the PC-59 \cite{mottaghi2014role} dataset, while remaining competitive on the PC-459 \cite{mottaghi2014role} and PAS-20 \cite{everingham2010pascal} datasets. Although \ourmethod achieves the best performance on the PAS-20 dataset when the contribution of the out-of-vocabulary classifier is set to 0.9, this setting yields lower performance on the other benchmarks. Consequently, we assign contributions of 0.8 and 0.2 to the out-of-vocabulary and in-vocabulary classifiers, respectively. By predicting class-specific frequency-aware temperatures, FATS adaptively calibrates the in-vocabulary logits to improve confidence balance across semantic classes, which are subsequently fused with the out-of-vocabulary logits to produce the final segmentation map. This analysis further indicates that the predictions from the two classifiers should be balanced to preserve both closed-set recognition and open-set generalization.

\subsection{Comprehensive Comparisons with State-of-The-Art Methods}
\label{sec:comprehensive_comparisons}

Due to space limitations in the main text, we present an extended comparison with state-of-the-art methods in Table \ref{tab:full_sota}. These comprehensive results further indicate that \ourmethod exhibits superior performance across the majority of evaluation benchmarks, demonstrating its exceptional capabilities in open-vocabulary segmentation tasks.

\begin{table*}[!t]
    \centering
    \settablefont
    \setlength{\tabcolsep}{2pt}
    \renewcommand{\arraystretch}{1.04}
    \definecolor{freqblue}{HTML}{B1C7D9}
    \definecolor{mlpgreen}{HTML}{CAF3E5}
    \setbox0=\hbox{Freq. Temp.}
    \edef\statwidth{\the\dimexpr(\linewidth-\wd0-22\tabcolsep-\arrayrulewidth-0.2pt)/10\relax}
    \def\statclass#1{\makebox[\statwidth][c]{\fontsize{7.6}{9}\selectfont #1}}
    \def\tcell#1#2{%
        \cellcolor{freqblue!\the\numexpr10+#1*90/100\relax!white}%
        \makebox[\statwidth][c]{#2}}
    \def\mcell#1#2{%
        \cellcolor{mlpgreen!\the\numexpr10+#1*90/100\relax!white}%
        \makebox[\statwidth][c]{#2}}
    \caption{Frequency and MLP temperature statistics for Head Classes.}
    \label{tab:frequency_head}
    \begin{tabular}{c|*{10}{c}}
        \toprule[1pt]
        \rowcolor[HTML]{F2F2F2}
        Class & \statclass{person} & \statclass{palm tree} & \statclass{tree} & \statclass{grass} & \statclass{plate}
            & \statclass{building} & \statclass{sky} & \statclass{road} & \statclass{sidewalk} & \statclass{bed} \\
        \hline\hline
        Frequency & \tcell{100}{0.101} & \tcell{54}{0.055} & \tcell{54}{0.055} & \tcell{40}{0.040} & \tcell{29}{0.029}
            & \tcell{29}{0.029} & \tcell{23}{0.023} & \tcell{23}{0.023} & \tcell{21}{0.021} & \tcell{11}{0.011} \\
        Freq. Temp. & \tcell{100}{4.000} & \tcell{54}{3.225} & \tcell{54}{3.225} & \tcell{40}{2.859} & \tcell{29}{2.543}
            & \tcell{29}{2.538} & \tcell{23}{2.325} & \tcell{23}{2.314} & \tcell{21}{2.228} & \tcell{11}{1.741} \\
        MLP Temp. & \mcell{19}{0.773} & \mcell{31}{1.224} & \mcell{25}{1.007} & \mcell{80}{3.190} & \mcell{23}{0.922}
            & \mcell{48}{1.906} & \mcell{36}{1.439} & \mcell{61}{2.427} & \mcell{92}{3.678} & \mcell{18}{0.733} \\
        \hline
        \rowcolor[HTML]{F2F2F2}
        Class & \statclass{table} & \statclass{window} & \statclass{fence} & \statclass{ceiling} & \statclass{cabinet}
            & \statclass{earth} & \statclass{floor} & \statclass{chair} & \statclass{door} & \statclass{sofa} \\
        \hline\hline
        Frequency & \tcell{10}{0.010} & \tcell{10}{0.010} & \tcell{9}{0.009} & \tcell{8}{0.008} & \tcell{8}{0.008}
            & \tcell{7}{0.007} & \tcell{6}{0.006} & \tcell{6}{0.006} & \tcell{6}{0.006} & \tcell{6}{0.006} \\
        Freq. Temp. & \tcell{10}{1.689} & \tcell{10}{1.681} & \tcell{9}{1.634} & \tcell{8}{1.589} & \tcell{8}{1.550}
            & \tcell{7}{1.502} & \tcell{6}{1.422} & \tcell{6}{1.418} & \tcell{6}{1.414} & \tcell{6}{1.388} \\
        MLP Temp. & \mcell{37}{1.496} & \mcell{61}{2.454} & \mcell{46}{1.840} & \mcell{22}{0.868} & \mcell{35}{1.386}
            & \mcell{64}{2.573} & \mcell{46}{1.837} & \mcell{25}{0.986} & \mcell{20}{0.797} & \mcell{21}{0.826} \\
        \bottomrule[1pt]
    \end{tabular}

    \par\medskip
    \caption{Frequency and MLP temperature statistics for Middle Classes.}
    \label{tab:frequency_middle}
    \begin{tabular}{c|*{10}{c}}
        \toprule[1pt]
        \rowcolor[HTML]{F2F2F2}
        Class & \statclass{sea} & \statclass{sand} & \statclass{river} & \statclass{plant} & \statclass{wall}
            & \statclass{food} & \statclass{mountain} & \statclass{curtain} & \statclass{rug} & \statclass{water} \\
        \hline\hline
        Frequency & \tcell{23}{0.023} & \tcell{10}{0.010} & \tcell{6}{0.006} & \tcell{5}{0.005} & \tcell{5}{0.005}
            & \tcell{5}{0.005} & \tcell{5}{0.005} & \tcell{5}{0.005} & \tcell{5}{0.005} & \tcell{4}{0.004} \\
        Freq. Temp. & \tcell{23}{2.331} & \tcell{10}{1.699} & \tcell{6}{1.361} & \tcell{5}{1.351} & \tcell{5}{1.334}
            & \tcell{5}{1.325} & \tcell{5}{1.315} & \tcell{5}{1.291} & \tcell{5}{1.264} & \tcell{4}{1.226} \\
        MLP Temp. & \mcell{29}{1.155} & \mcell{38}{1.516} & \mcell{23}{0.902} & \mcell{55}{2.181} & \mcell{57}{2.264}
            & \mcell{30}{1.198} & \mcell{23}{0.933} & \mcell{50}{1.995} & \mcell{42}{1.677} & \mcell{24}{0.972} \\
        \hline
        \rowcolor[HTML]{F2F2F2}
        Class & \statclass{refrigerator} & \statclass{skyscraper} & \statclass{airplane} & \statclass{oven} & \statclass{mirror}
            & \statclass{toilet} & \statclass{traffic light} & \statclass{desk} & \statclass{counter} & \statclass{boat} \\
        \hline\hline
        Frequency & \tcell{4}{0.004} & \tcell{3}{0.003} & \tcell{4}{0.004} & \tcell{4}{0.004} & \tcell{4}{0.004}
            & \tcell{4}{0.004} & \tcell{1}{0.001} & \tcell{3}{0.003} & \tcell{3}{0.003} & \tcell{3}{0.003} \\
        Freq. Temp. & \tcell{4}{1.213} & \tcell{3}{1.021} & \tcell{4}{1.192} & \tcell{4}{1.187} & \tcell{4}{1.169}
            & \tcell{4}{1.144} & \tcell{1}{0.268} & \tcell{3}{1.099} & \tcell{3}{1.091} & \tcell{3}{1.086} \\
        MLP Temp. & \mcell{6}{0.250} & \mcell{25}{1.001} & \mcell{6}{0.250} & \mcell{6}{0.250} & \mcell{24}{0.955}
            & \mcell{24}{0.965} & \mcell{6}{0.250} & \mcell{6}{0.250} & \mcell{25}{0.995} & \mcell{6}{0.250} \\
        \bottomrule[1pt]
    \end{tabular}

    \par\medskip
    \caption{Frequency and MLP temperature statistics for Tail Classes.}
    \label{tab:frequency_tail}
    \begin{tabular}{c|*{10}{c}}
        \toprule[1pt]
        \rowcolor[HTML]{F2F2F2}
        Class & \statclass{rock} & \statclass{shelf} & \statclass{bench} & \statclass{cup} & \statclass{plant pots}
            & \statclass{hill} & \statclass{flower} & \statclass{vase} & \statclass{book} & \statclass{animal} \\
        \hline\hline
        Frequency & \tcell{3}{0.003} & \tcell{3}{0.003} & \tcell{4}{0.004} & \tcell{3}{0.003} & \tcell{3}{0.003}
            & \tcell{2}{0.002} & \tcell{2}{0.002} & \tcell{2}{0.002} & \tcell{2}{0.002} & \tcell{2}{0.002} \\
        Freq. Temp. & \tcell{3}{1.054} & \tcell{3}{1.029} & \tcell{4}{1.194} & \tcell{3}{1.013} & \tcell{3}{1.006}
            & \tcell{2}{0.975} & \tcell{2}{0.919} & \tcell{2}{0.917} & \tcell{2}{0.901} & \tcell{2}{0.892} \\
        MLP Temp. & \mcell{23}{0.920} & \mcell{24}{0.966} & \mcell{33}{1.324} & \mcell{20}{0.802} & \mcell{19}{0.751}
            & \mcell{31}{1.251} & \mcell{18}{0.731} & \mcell{6}{0.250} & \mcell{6}{0.250} & \mcell{31}{1.231} \\
        \hline
        \rowcolor[HTML]{F2F2F2}
        Class & \statclass{sink} & \statclass{bicycle} & \statclass{clock} & \statclass{bottle} & \statclass{bridge}
            & \statclass{microwave} & \statclass{blanket} & \statclass{apparel} & \statclass{towel} & \statclass{pillow} \\
        \hline\hline
        Frequency & \tcell{2}{0.002} & \tcell{2}{0.002} & \tcell{2}{0.002} & \tcell{2}{0.002} & \tcell{1}{0.001}
            & \tcell{1}{0.001} & \tcell{1}{0.001} & \tcell{4}{0.004} & \tcell{1}{0.001} & \tcell{0}{0.000} \\
        Freq. Temp. & \tcell{2}{0.890} & \tcell{2}{0.887} & \tcell{2}{0.842} & \tcell{2}{0.832} & \tcell{1}{0.791}
            & \tcell{1}{0.298} & \tcell{1}{0.287} & \tcell{4}{1.141} & \tcell{1}{0.256} & \tcell{0}{0.250} \\
        MLP Temp. & \mcell{6}{0.250} & \mcell{6}{0.250} & \mcell{6}{0.250} & \mcell{7}{0.277} & \mcell{27}{1.085}
            & \mcell{6}{0.250} & \mcell{23}{0.924} & \mcell{62}{2.480} & \mcell{29}{1.172} & \mcell{6}{0.250} \\
        \bottomrule[1pt]
    \end{tabular}

    \par\medskip
    \caption{MLP temperature statistics for Unseen Classes.}
    \label{tab:frequency_unseen}
    \begin{tabular}{c|*{10}{c}}
        \toprule[1pt]
        \rowcolor[HTML]{F2F2F2}
        Class & \statclass{signboard} & \statclass{path} & \statclass{runway} & \statclass{case} & \statclass{wardrobe}
            & \statclass{poster} & \statclass{dirt track} & \statclass{pier} & \statclass{painting} & \statclass{sculpture} \\
        \hline\hline
        MLP Temp. & \mcell{74}{2.961} & \mcell{59}{2.351} & \mcell{52}{2.079} & \mcell{50}{1.993} & \mcell{48}{1.924}
            & \mcell{47}{1.891} & \mcell{43}{1.731} & \mcell{42}{1.677} & \mcell{39}{1.555} & \mcell{37}{1.481} \\
        \hline
        \rowcolor[HTML]{F2F2F2}
        Class & \statclass{land} & \statclass{coffee table} & \statclass{bag} & \statclass{booth} & \statclass{field}
            & \statclass{canopy} & \statclass{ashcan} & \statclass{step} & \statclass{stage} & \statclass{cushion} \\
        \hline\hline
        MLP Temp. & \mcell{36}{1.434} & \mcell{35}{1.390} & \mcell{35}{1.389} & \mcell{35}{1.386} & \mcell{34}{1.353}
            & \mcell{33}{1.329} & \mcell{32}{1.291} & \mcell{32}{1.282} & \mcell{32}{1.276} & \mcell{31}{1.255} \\
        \hline
        \rowcolor[HTML]{F2F2F2}
        Class & \statclass{ottoman} & \statclass{bar} & \statclass{hovel} & \statclass{tower} & \statclass{awning}
            & \statclass{lake} & \statclass{flag} & \statclass{countertop} & \statclass{bathtub} & \statclass{computer} \\
        \hline\hline
        MLP Temp. & \mcell{31}{1.243} & \mcell{31}{1.243} & \mcell{31}{1.230} & \mcell{30}{1.212} & \mcell{29}{1.150}
            & \mcell{29}{1.147} & \mcell{28}{1.139} & \mcell{28}{1.105} & \mcell{28}{1.103} & \mcell{27}{1.070} \\
        \hline
        \rowcolor[HTML]{F2F2F2}
        Class & \statclass{basket} & \statclass{column} & \statclass{cradle} & \statclass{seat} & \statclass{stool}
            & \statclass{armchair} & \statclass{buffet} & \statclass{stairway} & \statclass{bookcase} & \statclass{pedestal} \\
        \hline\hline
        MLP Temp. & \mcell{25}{1.010} & \mcell{25}{0.992} & \mcell{23}{0.939} & \mcell{23}{0.933} & \mcell{23}{0.908}
            & \mcell{23}{0.902} & \mcell{22}{0.891} & \mcell{22}{0.870} & \mcell{20}{0.799} & \mcell{20}{0.795} \\
        \bottomrule[1pt]
    \end{tabular}
\end{table*}

\begin{table*}[!t]
    \centering
    \settablefont
    \caption{Per-class IoU statistics of our proposed {\upshape\ourmethod} on selected classes of the A-150 \cite{zhou2019semantic} dataset.}
    \label{tab:ade_iou_3541}
    \setlength{\tabcolsep}{2pt}
    \renewcommand{\arraystretch}{1.06}
    \definecolor{iouyellow}{HTML}{F9F4CF}
    \setbox0=\hbox{IoU(baseline)}
    \edef\iouwidth{\the\dimexpr(\linewidth-\wd0-22\tabcolsep-\arrayrulewidth-0.2pt)/10\relax}
    \def\iclass#1{\parbox[c]{\iouwidth}{\centering\fontsize{8}{9}\selectfont\strut #1\strut}}
    \def\ioucell#1#2{%
        \cellcolor{iouyellow!\the\numexpr5+#1*95/100\relax!white}%
        \makebox[\iouwidth][c]{#2}}

    \begin{tabular}{c|*{10}{c}}
        \toprule[1pt]
        \rowcolor[HTML]{F2F2F2}
        Class
            & \iclass{wall} & \iclass{sky} & \iclass{floor} & \iclass{tree} & \iclass{ceiling}
            & \iclass{road} & \iclass{bed} & \iclass{window-\\pane} & \iclass{grass} & \iclass{cabinet} \\
        \hline\hline
        IoU(ours)
            & \ioucell{72}{71.8} & \ioucell{93}{93.4} & \ioucell{54}{54.0} & \ioucell{73}{72.8} & \ioucell{80}{79.7}
            & \ioucell{78}{78.0} & \ioucell{82}{82.4} & \ioucell{43}{42.7} & \ioucell{64}{63.7} & \ioucell{59}{58.5} \\
        \hline
        IoU(baseline)
            & \ioucell{72}{72.1} & \ioucell{93}{93.3} & \ioucell{54}{53.6} & \ioucell{72}{71.8} & \ioucell{79}{79.4}
            & \ioucell{76}{76.4} & \ioucell{82}{81.5} & \ioucell{43}{42.8} & \ioucell{60}{59.8} & \ioucell{57}{57.4} \\
        \hline

        \rowcolor[HTML]{F2F2F2}
        Class
            & \iclass{sidewalk} & \iclass{person} & \iclass{earth} & \iclass{door} & \iclass{table}
            & \iclass{mountain} & \iclass{plant} & \iclass{curtain} & \iclass{chair} & \iclass{car} \\
        \hline\hline
        IoU(ours)
            & \ioucell{52}{52.4} & \ioucell{77}{77.4} & \ioucell{1}{1.2} & \ioucell{34}{34.2} & \ioucell{49}{48.8}
            & \ioucell{42}{42.0} & \ioucell{52}{51.5} & \ioucell{63}{63.4} & \ioucell{55}{54.8} & \ioucell{77}{76.6} \\
        \hline
        IoU(baseline)
            & \ioucell{51}{51.3} & \ioucell{74}{74.2} & \ioucell{1}{0.7} & \ioucell{34}{34.2} & \ioucell{48}{48.0}
            & \ioucell{44}{43.7} & \ioucell{50}{49.8} & \ioucell{65}{65.0} & \ioucell{52}{51.7} & \ioucell{74}{74.0} \\
        \hline

        \rowcolor[HTML]{F2F2F2}
        Class
            & \iclass{water} & \iclass{painting} & \iclass{sofa} & \iclass{shelf} & \iclass{house\\exterior}
            & \iclass{sea} & \iclass{mirror} & \iclass{rug} & \iclass{field} & \iclass{armchair} \\
        \hline\hline
        IoU(ours)
            & \ioucell{7}{7.1} & \ioucell{60}{60.1} & \ioucell{67}{67.2} & \ioucell{38}{37.6} & \ioucell{25}{25.2}
            & \ioucell{50}{49.5} & \ioucell{60}{60.0} & \ioucell{19}{19.3} & \ioucell{14}{13.5} & \ioucell{44}{44.1} \\
        \hline
        IoU(baseline)
            & \ioucell{6}{6.1} & \ioucell{47}{46.8} & \ioucell{69}{68.9} & \ioucell{39}{38.5} & \ioucell{27}{27.3}
            & \ioucell{49}{48.6} & \ioucell{60}{59.5} & \ioucell{20}{19.6} & \ioucell{9}{9.0} & \ioucell{37}{36.7} \\
        \hline

        \rowcolor[HTML]{F2F2F2}
        Class
            & \iclass{seat} & \iclass{fence} & \iclass{wardrobe} & \iclass{lamp} & \iclass{railing}
            & \iclass{cushion} & \iclass{pedestal} & \iclass{refrigerator} & \iclass{sign-\\board} & \iclass{chest of\\drawers} \\
        \hline\hline
        IoU(ours)
            & \ioucell{45}{45.5} & \ioucell{38}{37.9} & \ioucell{26}{26.2} & \ioucell{56}{56.2} & \ioucell{30}{30.1}
            & \ioucell{26}{26.1} & \ioucell{0}{0.2} & \ioucell{61}{61.5} & \ioucell{21}{20.7} & \ioucell{29}{29.2} \\
        \hline
        IoU(baseline)
            & \ioucell{44}{43.8} & \ioucell{34}{34.5} & \ioucell{12}{11.9} & \ioucell{56}{56.3} & \ioucell{23}{23.4}
            & \ioucell{25}{24.5} & \ioucell{0}{0.0} & \ioucell{55}{55.4} & \ioucell{18}{17.9} & \ioucell{31}{31.1} \\
        \hline

        \rowcolor[HTML]{F2F2F2}
        Class
            & \iclass{counter} & \iclass{sand} & \iclass{sky-\\scraper} & \iclass{fireplace} & \iclass{box}
            & \iclass{path} & \iclass{runway} & \iclass{pillow} & \iclass{screen\\door} & \iclass{river} \\
        \hline\hline
        IoU(ours)
            & \ioucell{26}{26.1} & \ioucell{56}{55.9} & \ioucell{29}{28.9} & \ioucell{42}{42.0} & \ioucell{16}{15.7}
            & \ioucell{13}{12.9} & \ioucell{56}{55.8} & \ioucell{1}{1.0} & \ioucell{44}{43.6} & \ioucell{12}{12.3} \\
        \hline
        IoU(baseline)
            & \ioucell{19}{18.8} & \ioucell{53}{53.2} & \ioucell{29}{28.7} & \ioucell{23}{23.2} & \ioucell{18}{18.4}
            & \ioucell{12}{11.8} & \ioucell{30}{29.8} & \ioucell{2}{1.8} & \ioucell{27}{26.6} & \ioucell{10}{9.7} \\
        \hline

        \rowcolor[HTML]{F2F2F2}
        Class
            & \iclass{bookcase} & \iclass{window\\screen} & \iclass{coffee\\table} & \iclass{toilet} & \iclass{flower}
            & \iclass{bench} & \iclass{stove} & \iclass{countertop} & \iclass{palm\\tree} & \iclass{kitchen\\island} \\
        \hline\hline
        IoU(ours)
            & \ioucell{11}{10.6} & \ioucell{7}{6.9} & \ioucell{55}{54.8} & \ioucell{86}{86.3} & \ioucell{36}{35.8}
            & \ioucell{43}{42.6} & \ioucell{58}{58.4} & \ioucell{25}{25.2} & \ioucell{38}{38.1} & \ioucell{22}{22.1} \\
        \hline
        IoU(baseline)
            & \ioucell{8}{7.6} & \ioucell{6}{5.6} & \ioucell{45}{44.6} & \ioucell{84}{84.3} & \ioucell{31}{31.3}
            & \ioucell{34}{34.4} & \ioucell{36}{36.4} & \ioucell{24}{23.6} & \ioucell{30}{30.2} & \ioucell{16}{16.4} \\
        \hline

        \rowcolor[HTML]{F2F2F2}
        Class
            & \iclass{computer} & \iclass{swivel\\chair} & \iclass{bar} & \iclass{arcade\\machine} & \iclass{hovel}
            & \iclass{bus} & \iclass{towel} & \iclass{light\\bulb} & \iclass{truck} & \iclass{television\\receiver} \\
        \hline\hline
        IoU(ours)
            & \ioucell{30}{30.1} & \ioucell{2}{2.2} & \ioucell{7}{7.1} & \ioucell{48}{47.9} & \ioucell{26}{25.7}
            & \ioucell{51}{50.8} & \ioucell{55}{55.3} & \ioucell{30}{30.4} & \ioucell{31}{30.8} & \ioucell{59}{58.8} \\
        \hline
        IoU(baseline)
            & \ioucell{25}{24.7} & \ioucell{0}{0.0} & \ioucell{5}{4.6} & \ioucell{20}{20.3} & \ioucell{24}{24.2}
            & \ioucell{36}{36.2} & \ioucell{52}{52.3} & \ioucell{30}{29.6} & \ioucell{19}{19.0} & \ioucell{53}{52.5} \\
        \hline

        \rowcolor[HTML]{F2F2F2}
        Class
            & \iclass{awning} & \iclass{street-\\light} & \iclass{chandelier} & \iclass{booth} & \iclass{dirt\\track}
            & \iclass{apparel} & \iclass{land} & \iclass{bannister} & \iclass{escalator} & \iclass{bottle} \\
        \hline\hline
        IoU(ours)
            & \ioucell{11}{11.0} & \ioucell{10}{10.0} & \ioucell{51}{51.5} & \ioucell{21}{20.6} & \ioucell{1}{0.5}
            & \ioucell{11}{11.0} & \ioucell{2}{2.3} & \ioucell{11}{10.9} & \ioucell{45}{45.2} & \ioucell{27}{27.1} \\
        \hline
        IoU(baseline)
            & \ioucell{9}{9.0} & \ioucell{4}{4.4} & \ioucell{50}{50.3} & \ioucell{16}{15.6} & \ioucell{0}{0.4}
            & \ioucell{8}{7.6} & \ioucell{0}{0.0} & \ioucell{7}{7.3} & \ioucell{36}{36.4} & \ioucell{29}{29.2} \\
        \hline

        \rowcolor[HTML]{F2F2F2}
        Class
            & \iclass{buffet} & \iclass{stage} & \iclass{fountain} & \iclass{washer} & \iclass{stool}
            & \iclass{barrel} & \iclass{basket} & \iclass{tent} & \iclass{bag} & \iclass{minibike} \\
        \hline\hline
        IoU(ours)
            & \ioucell{0}{0.2} & \ioucell{10}{10.4} & \ioucell{24}{24.5} & \ioucell{70}{69.8} & \ioucell{26}{26.0}
            & \ioucell{21}{21.0} & \ioucell{40}{39.8} & \ioucell{90}{89.7} & \ioucell{22}{22.2} & \ioucell{73}{73.1} \\
        \hline
        IoU(baseline)
            & \ioucell{0}{0.1} & \ioucell{5}{5.4} & \ioucell{1}{1.3} & \ioucell{70}{70.0} & \ioucell{23}{22.5}
            & \ioucell{20}{20.0} & \ioucell{30}{30.2} & \ioucell{88}{87.7} & \ioucell{19}{19.4} & \ioucell{75}{74.7} \\
        \hline

        \rowcolor[HTML]{F2F2F2}
        Class
            & \iclass{oven} & \iclass{food} & \iclass{step} & \iclass{tank} & \iclass{trade\\name}
            & \iclass{microwave} & \iclass{plant\\pots} & \iclass{lake} & \iclass{blanket} & \iclass{sculpture} \\
        \hline\hline
        IoU(ours)
            & \ioucell{22}{22.2} & \ioucell{49}{48.9} & \ioucell{0}{0.1} & \ioucell{40}{40.5} & \ioucell{7}{6.8}
            & \ioucell{80}{80.2} & \ioucell{34}{34.4} & \ioucell{9}{8.8} & \ioucell{3}{3.2} & \ioucell{26}{26.3} \\
        \hline
        IoU(baseline)
            & \ioucell{18}{17.8} & \ioucell{44}{44.1} & \ioucell{0}{0.0} & \ioucell{30}{30.1} & \ioucell{1}{0.7}
            & \ioucell{80}{80.1} & \ioucell{35}{35.2} & \ioucell{3}{3.1} & \ioucell{3}{3.2} & \ioucell{19}{19.0} \\
        \hline

        \rowcolor[HTML]{F2F2F2}
        Class
            & \iclass{sconce} & \iclass{tray} & \iclass{ashcan} & \iclass{crt\\screen} & \iclass{plate}
            & \iclass{monitor} & \iclass{bulletin\\board} & \iclass{shower} & \iclass{radiator} & \iclass{clock} \\
        \hline\hline
        IoU(ours)
            & \ioucell{15}{15.1} & \ioucell{1}{1.4} & \ioucell{38}{38.4} & \ioucell{0}{0.5} & \ioucell{29}{29.3}
            & \ioucell{7}{6.7} & \ioucell{16}{15.7} & \ioucell{1}{0.8} & \ioucell{62}{61.9} & \ioucell{27}{26.5} \\
        \hline
        IoU(baseline)
            & \ioucell{13}{13.2} & \ioucell{0}{0.3} & \ioucell{29}{29.1} & \ioucell{0}{0.5} & \ioucell{2}{2.3}
            & \ioucell{5}{5.2} & \ioucell{15}{15.3} & \ioucell{0}{0.4} & \ioucell{53}{52.7} & \ioucell{27}{27.3} \\
        \bottomrule[1pt]
    \end{tabular}
\end{table*}

\begin{table*}[!t]
    \centering
    \settablefont
    \caption{Pixel count statistics for COCO \cite{caesar2018coco} classes. Pixel counts are reported in millions (M).}
    \label{tab:area_coco_pixel_counts}
    \renewcommand{\arraystretch}{1.05}
    \setlength{\tabcolsep}{2pt}
    \definecolor{areayellow}{HTML}{F9F4CF}

    \newcommand{\ccell}[1]{%
        \parbox[c][2.75em][c]{\dimexpr0.1\linewidth-2\tabcolsep-0.2pt\relax}{\centering\strut #1\strut}%
    }
    \newcommand{\acell}[2]{%
        \cellcolor{areayellow!\the\numexpr35+#1*65/100\relax!white}%
        \makebox[\dimexpr0.1\linewidth-2\tabcolsep-0.2pt\relax][c]{#2}%
    }

    \begin{tabular}{cc|cc|cc|cc|cc}
        \toprule[1pt]
        \rowcolor[HTML]{F2F2F2}
        Class & Pixel Counts & Class & Pixel Counts & Class & Pixel Counts
            & Class & Pixel Counts & Class & Pixel Counts \\
        \hline\hline
        \ccell{person} & \acell{100}{2933.6} &
        \ccell{laptop} & \acell{4}{122.9} &
        \ccell{banana} & \acell{3}{86.6} &
        \ccell{clock} & \acell{1}{41.4} &
        \ccell{tennis\\racket} & \acell{1}{18.9} \\

        \ccell{dining\\table} & \acell{37}{1094.2} &
        \ccell{refrigerator} & \acell{4}{121.5} &
        \ccell{cow} & \acell{3}{85.3} &
        \ccell{apple} & \acell{1}{39.8} &
        \ccell{remote} & \acell{1}{18.3} \\

        \ccell{bed} & \acell{11}{324.2} &
        \ccell{sandwich} & \acell{4}{120.9} &
        \ccell{potted\\plant} & \acell{3}{80.2} &
        \ccell{surfboard} & \acell{1}{38.1} &
        \ccell{knife} & \acell{1}{15.7} \\

        \ccell{pizza} & \acell{9}{268.1} &
        \ccell{oven} & \acell{4}{115.4} &
        \ccell{book} & \acell{3}{76.4} &
        \ccell{handbag} & \acell{1}{36.2} &
        \ccell{fork} & \acell{0}{11.9} \\

        \ccell{bowl} & \acell{8}{244.2} &
        \ccell{bench} & \acell{4}{113.9} &
        \ccell{donut} & \acell{2}{69.0} &
        \ccell{stop\\sign} & \acell{1}{35.0} &
        \ccell{snowboard} & \acell{0}{11.7} \\

        \ccell{bus} & \acell{8}{244.1} &
        \ccell{horse} & \acell{4}{113.1} &
        \ccell{broccoli} & \acell{2}{68.4} &
        \ccell{fire\\hydrant} & \acell{1}{35.0} &
        \ccell{scissors} & \acell{0}{11.6} \\

        \ccell{train} & \acell{8}{241.0} &
        \ccell{television\\receiver} & \acell{4}{111.5} &
        \ccell{sheep} & \acell{2}{65.0} &
        \ccell{cell\\phone} & \acell{1}{34.9} &
        \ccell{spoon} & \acell{0}{10.5} \\

        \ccell{chair} & \acell{7}{218.8} &
        \ccell{teddy\\bear} & \acell{4}{105.0} &
        \ccell{bottle} & \acell{2}{63.9} &
        \ccell{backpack} & \acell{1}{33.4} &
        \ccell{frisbee} & \acell{0}{10.0} \\

        \ccell{car} & \acell{7}{203.3} &
        \ccell{suitcase} & \acell{4}{104.0} &
        \ccell{bear} & \acell{2}{57.4} &
        \ccell{wine\\glass} & \acell{1}{33.2} &
        \ccell{skis} & \acell{0}{9.9} \\

        \ccell{cat} & \acell{7}{202.5} &
        \ccell{airplane} & \acell{4}{103.6} &
        \ccell{vase} & \acell{2}{57.0} &
        \ccell{microwave} & \acell{1}{29.9} &
        \ccell{mouse} & \acell{0}{7.2} \\

        \ccell{truck} & \acell{7}{200.7} &
        \ccell{zebra} & \acell{4}{103.1} &
        \ccell{sink} & \acell{2}{55.5} &
        \ccell{carrot} & \acell{1}{28.9} &
        \ccell{baseball\\glove} & \acell{0}{6.5} \\

        \ccell{couch} & \acell{7}{193.4} &
        \ccell{giraffe} & \acell{4}{102.7} &
        \ccell{bird} & \acell{2}{54.0} &
        \ccell{tie} & \acell{1}{26.0} &
        \ccell{toothbrush} & \acell{0}{6.0} \\

        \ccell{motorcycle} & \acell{5}{156.5} &
        \ccell{toilet} & \acell{3}{99.5} &
        \ccell{bicycle} & \acell{2}{52.7} &
        \ccell{kite} & \acell{1}{23.5} &
        \ccell{sports\\ball} & \acell{0}{5.2} \\

        \ccell{elephant} & \acell{5}{151.9} &
        \ccell{umbrella} & \acell{3}{97.1} &
        \ccell{orange} & \acell{2}{50.2} &
        \ccell{parking\\meter} & \acell{1}{21.9} &
        \ccell{baseball\\bat} & \acell{0}{4.7} \\

        \ccell{dog} & \acell{5}{148.7} &
        \ccell{cup} & \acell{3}{95.5} &
        \ccell{hot dog} & \acell{2}{48.1} &
        \ccell{traffic\\light} & \acell{1}{21.7} &
        \ccell{toaster} & \acell{0}{2.0} \\

        \ccell{cake} & \acell{5}{133.6} &
        \ccell{boat} & \acell{3}{88.1} &
        \ccell{keyboard} & \acell{2}{45.2} &
        \ccell{skateboard} & \acell{1}{20.0} &
        \ccell{hair\\drier} & \acell{0}{1.1} \\
        \bottomrule[1pt]
    \end{tabular}
\end{table*}

\subsection{Details of Different Class Frequency and Performance}
\label{sec:appendix_frequency}

Tables \ref{tab:frequency_head}, \ref{tab:frequency_middle}, \ref{tab:frequency_tail} and \ref{tab:frequency_unseen} detail the empirical frequencies computed across the test set of the A-150 \cite{zhou2019semantic} dataset, alongside the corresponding frequency temperatures and MLP temperatures derived using our proposed FATS module in Sect. III-B of the main text. It is worth noting that the empirical class-frequency vector used by the FATS module is computed exclusively from the COCO-Stuff \cite{caesar2018coco} training split. No annotations or class-frequency statistics from ADE20K \cite{zhou2019semantic}, Pascal-Context \cite{mottaghi2014role}, or Pascal-VOC \cite{everingham2010pascal} are used during FATS training or hyper-parameter selection. Here, $\mathcal{G}(\cdot)$ denotes the temperature prediction network implemented as a lightweight MLP. Specifically, we partition classes into head, middle, and tail groups according to class frequency using a uniform tertile split. Table \ref{tab:frequency_unseen} reports the MLP-inferred temperatures for unseen classes. Since these zero-shot classes are absent from the training split, their empirical frequencies cannot be computed, making frequency-derived temperature estimation infeasible. As theoretically motivated in Sect. III-B of the main text, the MLP predicts higher temperatures for high-frequency classes than for low-frequency classes, validating its ability to suppress head-class overconfidence. Furthermore, Tables \ref{tab:frequency_unseen} and \ref{tab:ade_iou_3541} show that our MLP-based temperature formulation substantially improves performance over the baseline on unseen classes such as ``runway'', ``painting'', and ``stage''. These robust zero-shot improvements demonstrate the effectiveness of our frequency-aware temperature scaling mechanism.

\subsection{Details of Different Class Scales}
\label{sec:appendix_scale}

As shown in Table \ref{tab:area_coco_pixel_counts}, the COCO \cite{caesar2018coco} training set exhibits a highly imbalanced pixel-level class distribution. A quantitative analysis reveals a severe scale difference: the cumulative pixel count of the dominant head class surpasses that of the rarest tail class by a staggering factor of 2,667. In dense prediction tasks such as OVS, such severe scale imbalance inevitably distorts the optimization landscape, allowing majority classes to dominate feature learning and suppress the representations of minority classes. This extreme scale ratio directly highlights the critical scale-related vulnerabilities that our proposed SATS module in Sect. III-C of the main text aims to address.

\subsection{Analysis of the Sensitivity of Hyper-Parameters}
\label{sec:hyperparameters}

\begin{table}[!t]
    \centering
    \settablefont
    \caption{Sensitivity analysis trained for 20K iterations on the hyper-parameter $\beta$ of the boundary-aware bias.}
    \label{tab:sup_abla_beta}
    \setlength{\tabcolsep}{11.6pt}
    \renewcommand{\arraystretch}{1.15}

    \begin{tabular}{c|ccccc}
        \toprule[1pt]
        \rowcolor[HTML]{F2F2F2}
        $\beta$ & A-847 & PC-459 & A-150 & PC-59 & PAS-20 \\
        \hline\hline
        0.5 & 13.2 & 13.0 & 32.3 & 54.7 & 94.9 \\
        1.0 & 13.3 & 13.0 & 31.9 & 54.9 & 94.7 \\
        \rowcolor[HTML]{E1FCF8}
        1.5
            & \textbf{13.5}
            & \textbf{13.4}
            & \textbf{32.4}
            & \textbf{54.9}
            & \textbf{94.9} \\
        2.0 & 13.1 & 13.2 & 32.1 & 54.9 & 94.7 \\
        2.5 & 13.1 & 13.0 & 32.2 & 54.8 & 94.8 \\
        \bottomrule[1pt]
    \end{tabular}
\end{table}

\begin{figure}[!t]
    \centering
    \includegraphics[
        width=\columnwidth,keepaspectratio
    ]{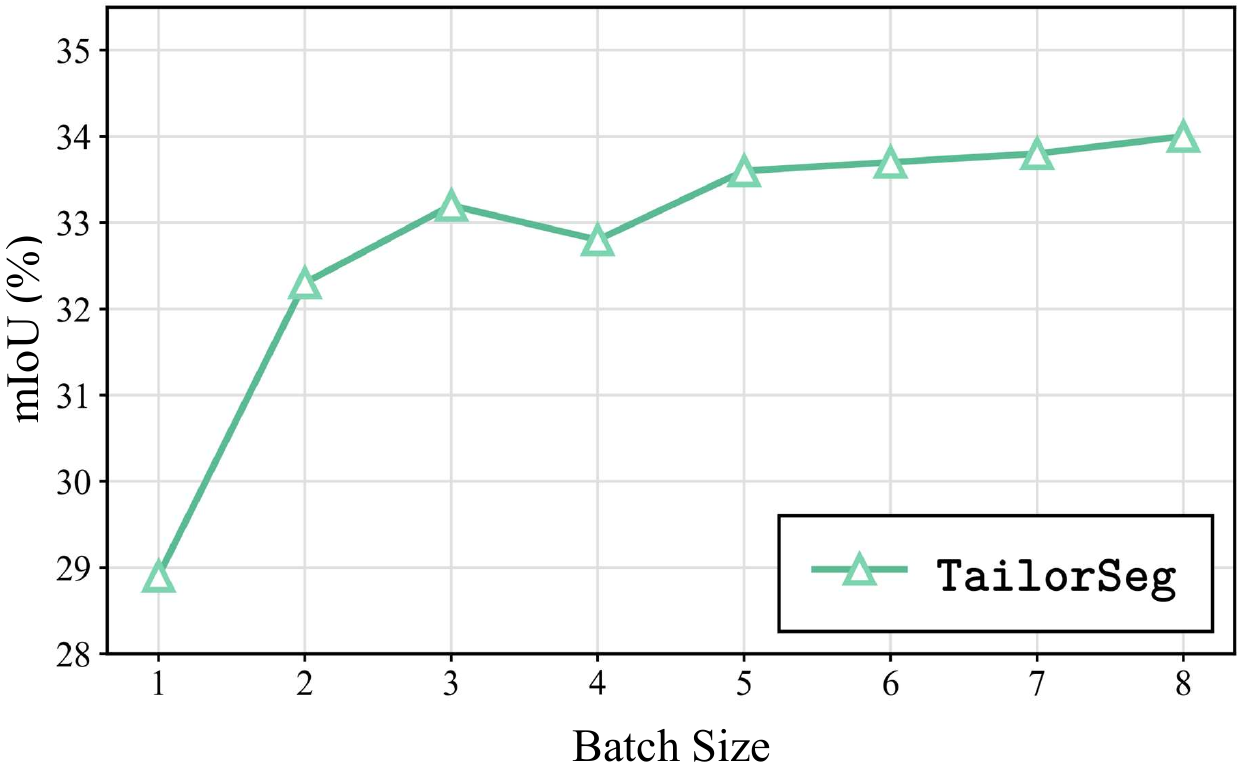}
    \caption{Impact of training batch size on segmentation performance. All variants are trained for 20K iterations.}
    \label{fig:bs}
\end{figure}

As shown in Table \ref{tab:sup_abla_beta}, we also investigate the sensitivity of the hyper-parameter $\beta$ that we utilize in scaling the boundary-aware attention bias, as mentioned in Sect. III-D of the main text. 
Compared to the unscaled configuration where $\beta=1.0$, setting the scaling factor $\beta$ to 1.5 yields consistent performance gains across major benchmarks. It is also worth noting that this optimal configuration achieves an improvement of 0.5\% in mIoU on the A-150 \cite{zhou2019semantic} dataset. However, excessively large scaling factors, such as 2.0 or 2.5, negatively impact the model, leading to a performance drop of 0.4\% in mIoU on the A-847 \cite{zhou2019semantic} dataset. These results underscore the necessity of appropriate bias scaling. While applying a scaling parameter to the raw attention bias outperforms the unscaled configuration, carefully scaling this hyper-parameter is crucial to prevent subsequent performance degradation. Consequently, we adopt $\beta=1.5$ as the default setting for our proposed \ourmethod.

\subsection{Analysis of the Impact of Various Batch Sizes}
\label{sec:batch_sizes}

\begin{table}[!t]
    \centering
    \settablefont
    \caption{An extended component-wise ablation study of three independent runs on the A-150 \cite{zhou2019semantic} dataset. \textcolor{violet}{$\pm$Std} denotes the standard deviation across three runs.}
    \label{tab:ablation_result}
    \setlength{\tabcolsep}{8.1pt}
    \renewcommand{\arraystretch}{1.18}

    \begin{tabular}{ccc|ccc|c}
        \toprule[1pt]
        \rowcolor[HTML]{F2F2F2}
        \makecell{FATS}
            & \makecell{SATS}
            & \makecell{BAAC}
            & \multicolumn{3}{c|}{mIoU}
            & $\mathrm{Mean}_{\color{violet}\pm\mathrm{Std}}$ \\
        \hline\hline

        & & &
        33.47 & 33.71 & 33.59
        & $33.59_{\color{violet}\pm0.12}$ \\

        \ding{51} & & &
        34.92 & 35.18 & 34.97
        & $35.02_{\color{violet}\pm0.14}$ \\

        & \ding{51} & &
        35.11 & 34.86 & 35.06
        & $35.01_{\color{violet}\pm0.13}$ \\

        & & \ding{51} &
        34.72 & 34.95 & 35.00
        & $34.89_{\color{violet}\pm0.15}$ \\

        \ding{51} & \ding{51} & &
        35.16 & 35.46 & 35.31
        & $35.31_{\color{violet}\pm0.15}$ \\

        \ding{51} & & \ding{51} &
        35.49 & 35.23 & 35.20
        & $35.31_{\color{violet}\pm0.16}$ \\

        & \ding{51} & \ding{51} &
        35.28 & 35.39 & 35.57
        & $35.41_{\color{violet}\pm0.15}$ \\

        \rowcolor[HTML]{E1FCF8}
        \ding{51} & \ding{51} & \ding{51} &
        \textbf{35.67} & \textbf{35.99} & \textbf{35.76}
        & $\textbf{35.81}_{\color{violet}\pm0.17}$ \\

        \bottomrule[1pt]
    \end{tabular}
\end{table}

To fully investigate the impact of various training batch sizes on model performance, we conduct a comprehensive analysis on the A-150 \cite{zhou2019semantic} dataset. 
The quantitative results, as detailed in Fig. \ref{fig:bs}, reveal a positive correlation between batch size and mIoU scores, with larger batch configurations yielding steady performance gains. Notably, when the batch size is set to 8, \ourmethod achieves a superior performance of 34.0\% in terms of mIoU. This phenomenon can be attributed to the faster convergence rate facilitated by larger training batch sizes.

\subsection{Statistical Significance Analysis of Component-Wise Ablations}
\label{sec:significance_ablation}

To assess the statistical reliability of the component-wise ablations, we conduct three independent runs on the A-150 \cite{zhou2019semantic} dataset and report the mean mIoU along with the standard deviation, as shown in Table \ref{tab:ablation_result}. The baseline achieves an mIoU of $33.6_{\color{violet}\pm0.12}$, indicating limited OVS performance. When FATS, SATS, and BAAC are applied individually, the mean mIoU improves to $35.0_{\color{violet}\pm0.14}$, $35.0_{\color{violet}\pm0.13}$, and $34.9_{\color{violet}\pm0.15}$, respectively, demonstrating the consistent contribution of each component. Among the two-module combinations, the model equipped with SATS and BAAC achieves the best result of $35.4_{\color{violet}\pm0.15}$, suggesting strong complementarity between these two components. Notably, integrating all three modules yields the highest mIoU of $35.8_{\color{violet}\pm0.17}$, improving upon the baseline by $2.2$ in mIoU while maintaining low variance. These results indicate that the proposed components provide complementary benefits and consistently improve segmentation performance.

\section{Additional Qualitative Results}
\label{sec:qualitative}

\subsection{Failure Cases}
\label{sec:Failure_Cases}

\begin{figure}[!t]
    \centering
    \includegraphics[
        width=\columnwidth,
        keepaspectratio
    ]{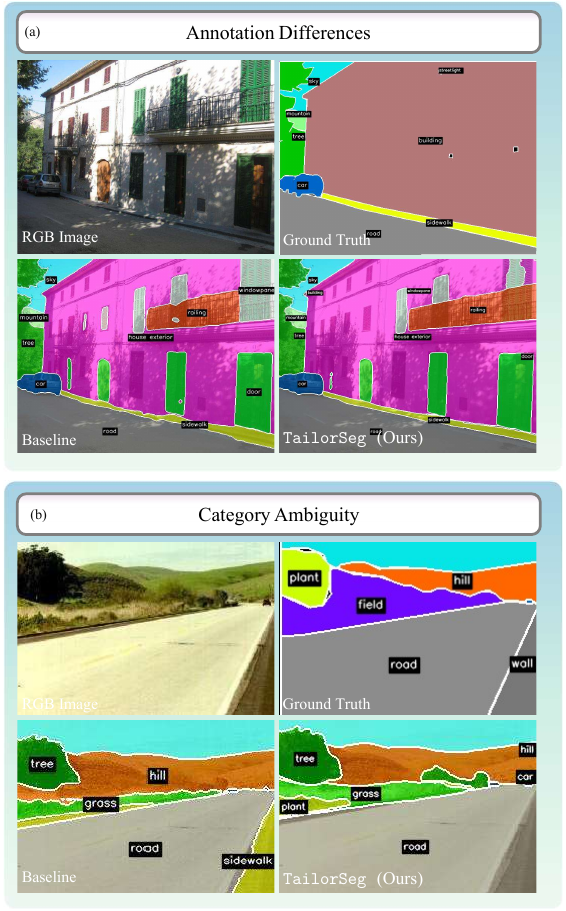}
    \caption{Failure cases under annotation differences and category ambiguity. (a) Differences in annotation granularity. (b) Category ambiguity among semantically related class names.}
    \label{fig:bad_dataset}
\end{figure}

\begin{figure*}[!t]
    \centering
    \includegraphics[width=0.88\textwidth,keepaspectratio]{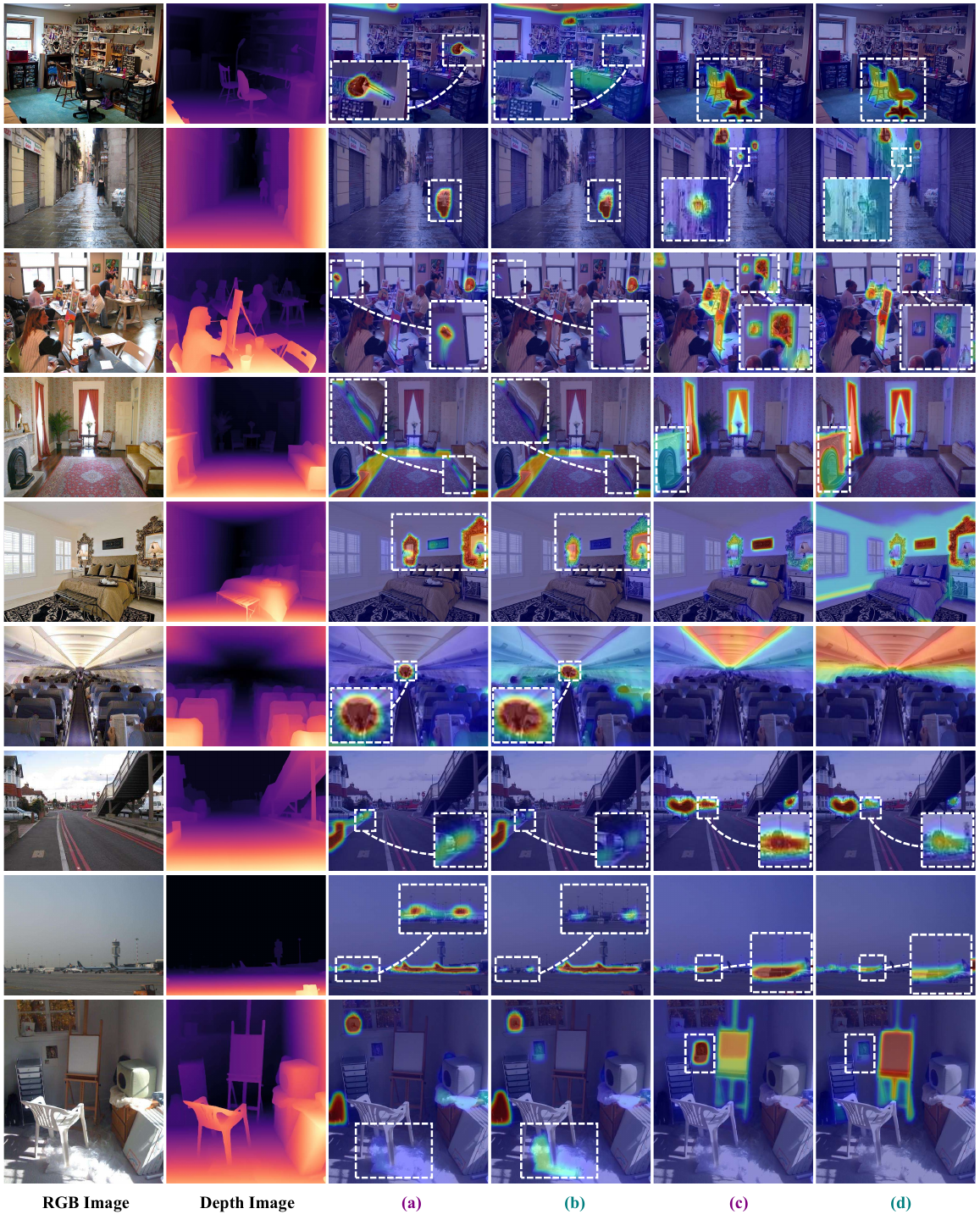}
    \caption{Additional qualitative comparisons of prediction probabilities. \textcolor{violet}{(a)} and \textcolor{violet}{(c)} denote \ourmethod's results, while \textcolor{teal}{(b)} and \textcolor{teal}{(d)} stand for results of the baseline model. Red and blue colors correspond to the high and low probabilities of predictions. White dashed boxes highlight areas of notable improvement.}
    \label{fig:appendix_pp}
\end{figure*}

\begin{figure*}[!t]
    \centering
    \includegraphics[width=0.89\textwidth]{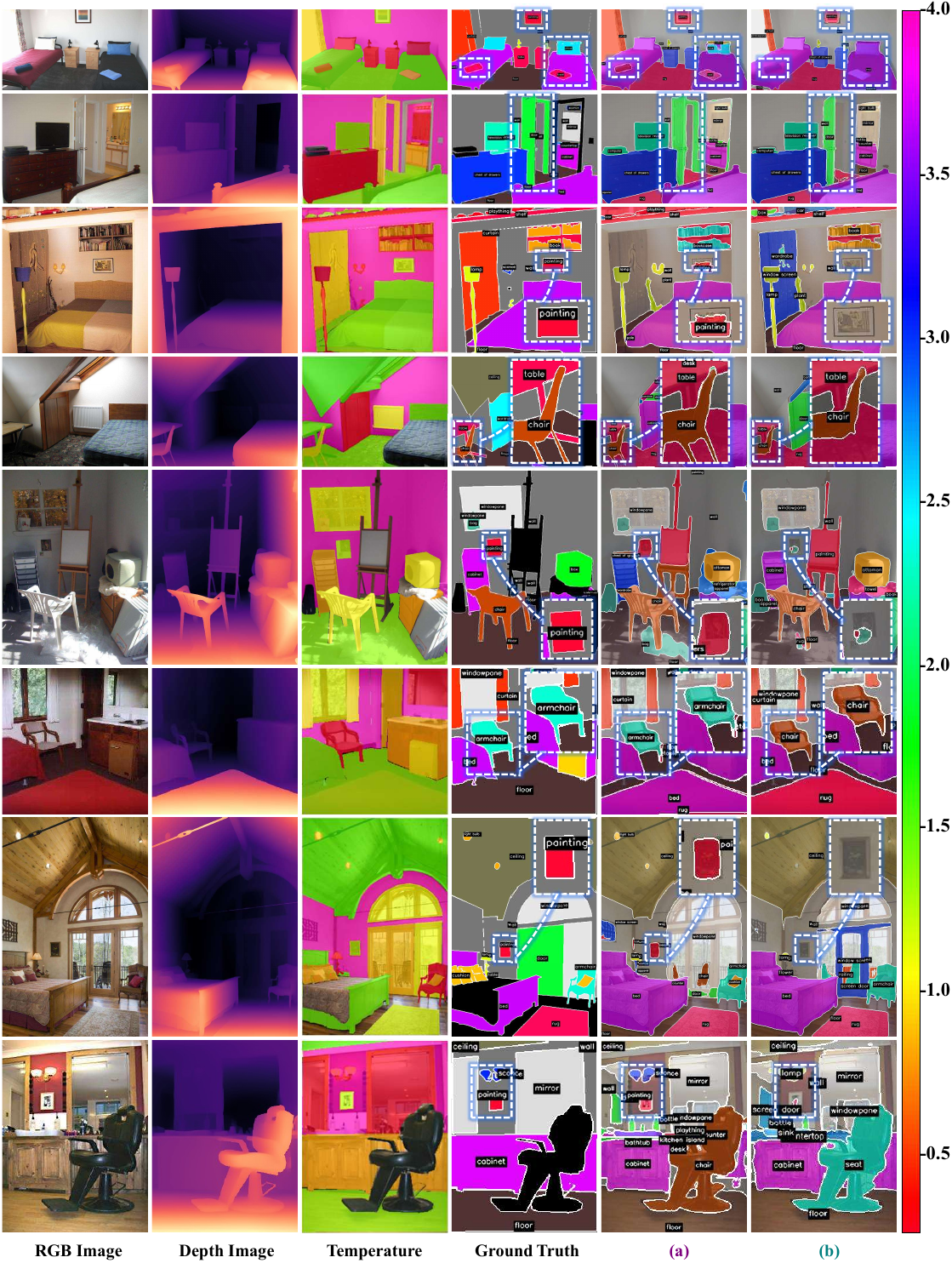}
    \centering
    \caption{Additional qualitative comparisons pertaining to semantic segmentation results between our proposed \ourmethod and the baseline model. \textcolor{violet}{(a)} shows segmentation results produced by \ourmethod (Ours), while \textcolor{teal}{(b)} denotes the corresponding results generated by the baseline model. We visualize frequency-aware temperatures generated by the FATS module in the third column using the color bar on the right.}
    \label{fig:supp_ss}
\end{figure*}

Although \ourmethod demonstrates robust generalization across diverse benchmarks, its evaluation can still be affected by benchmark-specific differences in annotation granularity and category ambiguity. Different benchmarks may describe similar visual regions at different semantic levels. When both coarse and fine-grained categories exist, models cannot readily infer the annotation granularity required by a particular benchmark, making it difficult to determine whether a region should be predicted as a complete object or divided into finer-grained semantic regions. As illustrated in Fig. \ref{fig:bad_dataset}(a), the ground truth assigns the entire facade to the coarse category ``building'', whereas \ourmethod decomposes it into ``house exterior'', ``windowpane'', ``railing'', and ``door''. Although these predictions preserve meaningful object boundaries, their granularity differs from that of the ground truth and they are therefore regarded as incorrect. 
Beyond annotation granularity, category ambiguity also arises among semantically related labels, such as ``chest of drawers'', ``wardrobe'', and ``cabinet''. As illustrated in Fig. \ref{fig:bad_dataset}(b), categories such as ``field'', ``grass'', ``plant'', and ``hill'' exhibit similar appearances. Both the baseline model and \ourmethod assign ``grass'' to a region annotated as ``field'' and produce additional fine-grained regions. Because the expected annotation granularity and category definitions are determined by each benchmark rather than by a particular model architecture, this limitation is common to all OVS models, which motivates the research on label calibration methods and evaluation protocols that account for semantically related categories and provide a more comprehensive assessment of zero-shot generalization.

\subsection{Prediction Probabilities Results}
\label{sec:prediction_probabilities}

To further demonstrate the generalization ability of \ourmethod in complex scenarios, we provide readers with qualitative visualizations of prediction probabilities. As illustrated in the second row of Figs. \ref{fig:appendix_pp}\textcolor{violet}{(c)} and \textcolor{teal}{(d)}, our proposed \ourmethod produces accurate prediction probabilities of the unseen target class ``streetlight'' in the distance, whereas the baseline model fails to produce confident predictions.
Due to the weak semantic signals of rare and small-scale objects, contextual features in the baseline are often absorbed into the background, resulting in inaccurate probability distributions.
Moreover, \ourmethod yields a more precise probability distribution within the target class, resulting in substantially more accurate boundaries. As shown in the fifth row of Figs. \ref{fig:appendix_pp}\textcolor{violet}{(a)} and \textcolor{teal}{(b)}, compared with the baseline model, \ourmethod produces more confident predictions for the target class ``mirror'', further highlighting the importance of incorporating geometric cues to improve boundary precision.

\subsection{OVS Prediction Results}
\label{sec:ovs_predictions}

As shown in Fig. \ref{fig:supp_ss}, we present additional results of open-vocabulary segmentation. The right-side color bar denotes the class-wise frequency-aware temperatures produced by the FATS module. To further confirm the validity of our proposed FATS module, we include predicted frequency-aware temperatures in the third column. 

It is evident that \ourmethod consistently outperforms the baseline model, which often struggles to overcome severe class imbalance and boundary ambiguity. This improvement is attributed to the combined utilization of FATS, SATS, and BAAC modules. 
Benefiting from the integration of semantic cues and geometric cues within the BAAC module in Sect. III-D of the main text, \ourmethod exhibits exceptional capabilities in boundary perception, as shown in Figs. \ref{fig:supp_ss} \textcolor{violet}{(a)} and \textcolor{teal}{(b)}. Specifically, \ourmethod produces precise boundaries of the target class ``chair'' that closely align with the ground truth, whereas the baseline model only generates coarse boundaries. Notably, \ourmethod also achieves highly accurate predictions for tail classes, such as ``towel'' and ``pillow'', owing to adaptive calibration of semantic confidence in the FATS module. Moreover, as observed in the first row of Fig. \ref{fig:supp_ss}, the baseline model only yields coarse boundaries of the target class ``painting'', while our model produces sharp boundaries that closely align with the ground truth.

These results suggest that \ourmethod not only exhibits exceptional performance in boundary precision, but also demonstrates robust generalization capabilities on tail, small-scale, and unseen classes, which complement our discussions in Sect. IV-D of the main text.

\section{Additional Clarifications}
\label{sec:clarifications}
\paragraph{\textbf{Why do MLP temperatures not strictly follow the observed class frequencies}}
\label{sec:MLP}
The MLP learns a class-dependent mapping from text embeddings to temperatures, supervised by frequency-derived targets from the COCO-Stuff training set. Unlike directly assigning temperatures from empirical frequencies, this learned mapping enables temperature prediction for both seen and unseen classes. Its outputs are not constrained to strictly preserve the frequency ordering, particularly on target datasets whose class distributions may differ from the training distribution. Therefore, deviations for individual classes do not necessarily indicate an implementation error or negate the overall benefit of the learned mapping. As shown in Table III of the main text, the MLP-based design outperforms the raw-frequency and selective-frequency alternatives across all three evaluated benchmarks, demonstrating improved overall segmentation performance despite these class-wise deviations.

\paragraph{\textbf{How does crop size differ from input image resolution}}
\label{sec:crop_size}
The $384\times384$ crop size refers to the spatial extent of each processing window, rather than the resolution of the complete test image. Image resizing and cropping therefore serve different
purposes: resizing determines the image scale, whereas cropping determines the region processed within each sliding window. In the input-resolution study discussed in Sect. \ref{sec:vfm_input_resolution}, we vary the test-image resizing settings while keeping the crop size fixed at $384\times384$. This experiment evaluates sensitivity to image scale under a fixed crop size. Its results should be distinguished from the main benchmark results obtained under their respective evaluation settings; matching mIoU values do not establish that two experiments use identical input resolutions.

\section{Broader Applications and Future Directions}
\label{sec:broader_impacts}
Our method advances open-vocabulary segmentation by reducing performance degradation on long-tailed and unseen categories, enabling robust scene parsing in safety-critical applications such as autonomous driving, disaster response, and robotic navigation. By improving the recognition of rare and small-scale objects, \ourmethod promotes more balanced semantic confidence and mitigates confidence collapse in tail classes. These findings provide a foundation for robust and broadly applicable OVS frameworks. Building on this foundation, our future work will explore extending \ourmethod from a static image-level calibration framework to a dynamic and adaptive system for open-world scene parsing. Such a system could estimate the reliability of semantic and geometric cues, adapt the calibration strength to each input scene, and incorporate hierarchical calibration for semantically related categories and dynamic geometry calibration, thereby improving robustness across complex scenarios.

\end{document}